%% file: main.tex
\documentclass[10pt,twocolumn,letterpaper]{article}

\usepackage[pagenumbers]{cvpr} 

\input{preamble}

\definecolor{cvprblue}{rgb}{0.21,0.49,0.74}

\usepackage[
    colorlinks=true,
    citecolor=cvprblue,
    linkcolor=purple,
    urlcolor=cvprblue
]{hyperref}

\def\confName{CVPR}
\def\confYear{2027}

\title{\ourmodel: Decomposing Photos into Multiple Layers}

\author{
Mridul Khurana$^{1*\dagger}$ \quad
Anirudth Nambirajan$^{2*}$ \quad
Philippe Bouttefroy$^{2}$\\
\\
$^{1}$Virginia Tech \quad
$^{2}$Apple
}

\begin{document}
\input{sections_arxiv/teaser}

\begingroup
\renewcommand\thefootnote{}%
\footnotetext{$^*$Equal contribution. \quad $^\dagger$Work done during internship at Apple.}
\footnotetext{\textit{mridul@vt.edu, \{a\_nambirajan, p\_bouttefroy\}@apple.com}}
\endgroup

\input{sections_arxiv/0_abstract}    
\input{sections_arxiv/1_intro}
\input{sections_arxiv/2_related_works}
\input{sections_arxiv/3_methods}
\input{sections_arxiv/4_data_generation}
\input{sections_arxiv/5_results}

\input{sections_arxiv/6_conclusion}

{
    \small
    \bibliographystyle{ieeenat_fullname}
    \bibliography{main}
}

\input{sections_arxiv/7_appendix}

\end{document}

%% file: preamble.tex
\usepackage{xspace}

\newcommand{\ourmodel}{PhotoPeel\xspace} 
\newcommand{\ppvar}[1]{\texttt{\char123{}\textsl{#1}\char125{}}}

\newif\ifshowcomments
\showcommentsfalse

\ifshowcomments
  \newcommand{\philippe}[1]{\noindent\textcolor{purple}{{Philippe: #1}}\xspace}
  \newcommand{\mridul}[1]{\noindent\textcolor{brown}{{Mridul: #1}}\xspace}
  \newcommand{\anirudth}[1]{\noindent\textcolor{blue}{{Anirudth: #1}}\xspace}
\else
  \newcommand{\philippe}[1]{\ignorespaces}
  \newcommand{\mridul}[1]{\ignorespaces}
  \newcommand{\anirudth}[1]{\ignorespaces}
\fi

\usepackage{multirow}
\usepackage{booktabs}
\usepackage{graphicx}
\usepackage{subcaption}
\usepackage{xcolor}
\usepackage[table]{xcolor}
\usepackage{tcolorbox}
\tcbuselibrary{breakable}
\usepackage{array}


%% file: sections_arxiv/teaser.tex
\twocolumn[{
    \renewcommand\twocolumn[1][]{#1}
    \maketitle
    \begin{center}
        \includegraphics[width=1\textwidth]{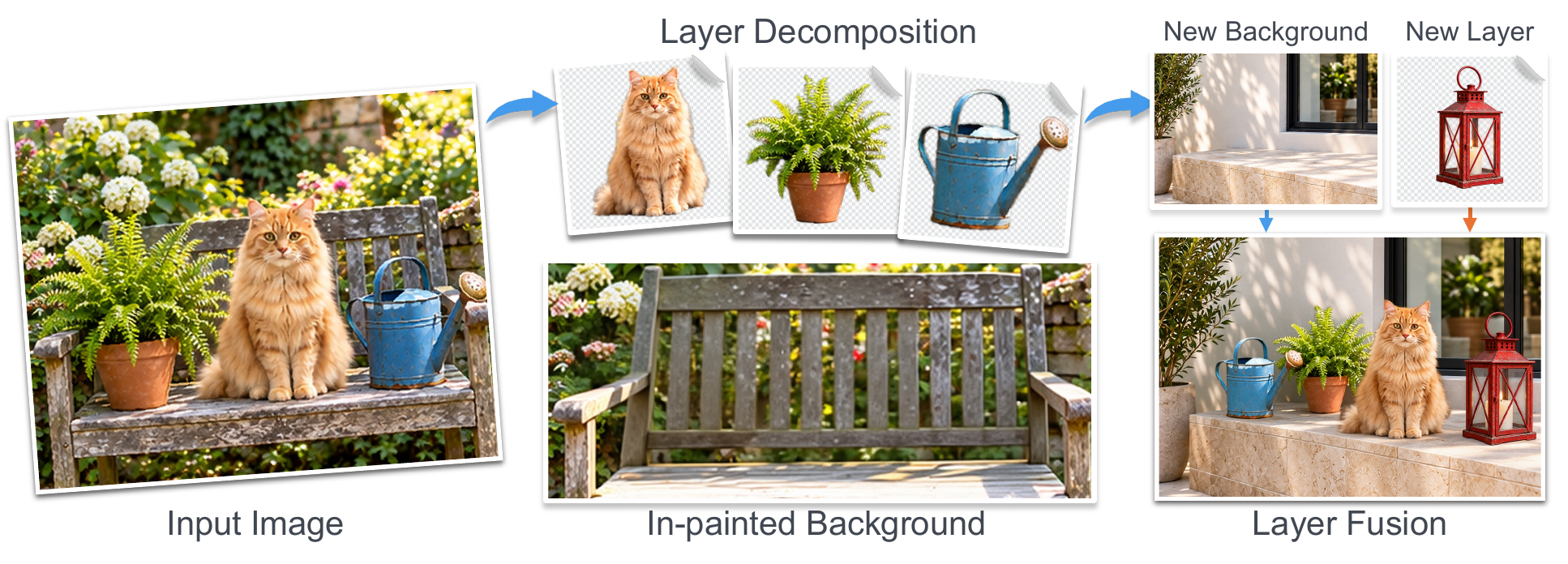}
        \captionof{figure}{\textbf{Layer decomposition and fusion with \ourmodel.} Given an input image, layer decomposition recovers multiple RGBA object layers and an inpainted background. Layer fusion combines these object layers and any additional objects into a new background seamlessly, allowing individual layers to be reused across scenes.}
        \label{fig:teaser}
    \end{center}
}]

%% file: sections_arxiv/0_abstract.tex
\begin{abstract}
Image layer decomposition converts an image into editable RGBA foreground layers and a background image. However, pretrained diffusion models typically use VAEs that encode only RGB images. Most decomposition methods therefore train a specialized RGBA-VAE or an additional alpha decoder, which adds a separate training stage before adapting the diffusion backbone.
We introduce \textbf{\ourmodel}, which adapts a pretrained diffusion transformer for multi-layer decomposition while keeping its original RGB-VAE frozen. Representing each foreground alpha matte as a grayscale image allows the same VAE to encode and decode color and alpha separately. Given an image and per-layer masks, \ourmodel jointly generates an inpainted RGB background and multiple RGBA foreground layers. To train \ourmodel, we introduce \textbf{\ourmodel{}-170k}, a synthetic dataset of 170k photorealistic scenes with clean background and 396k RGBA foreground layers. The same RGBA representation and dataset support the complementary task of layer fusion.
We empirically demonstrate that \ourmodel achieves strong decomposition performance on real image benchmarks.

\end{abstract}

%% file: sections_arxiv/1_intro.tex
\begin{figure*}[t]
        \centering
        \includegraphics[width=\linewidth]{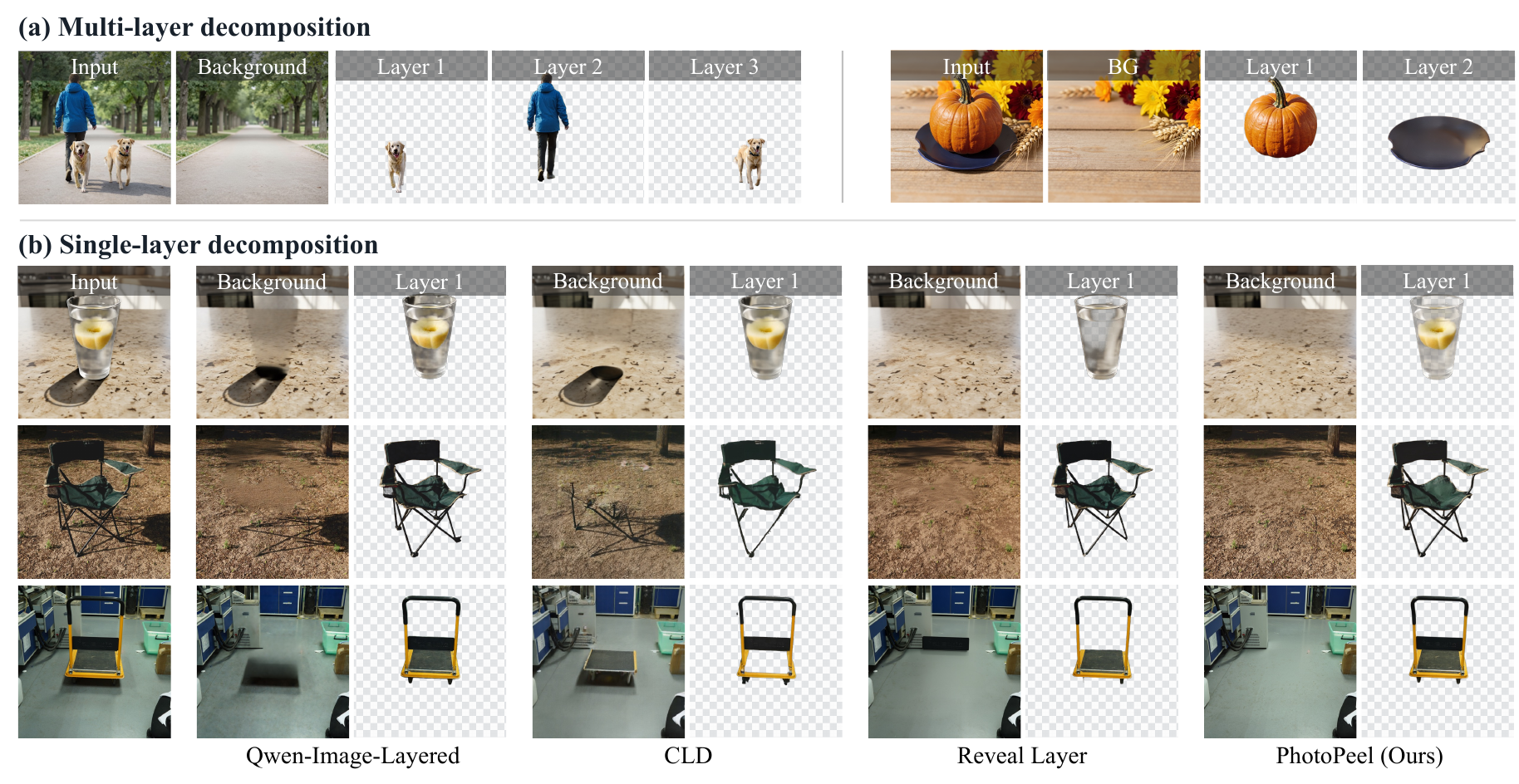}
        \vspace{-6mm}
    \caption{\textbf{Qualitative Results.} (a) \ourmodel simultaneously generates multiple RGBA foreground layers and an inpainted background in a single sampling process. (b) We compare state-of-the-art models on single-layer decomposition. \ourmodel better preserves foreground transparency, as seen in the extracted glass. It also shows stronger background inpainting when reconstructing the ground texture more faithfully after removing the green chair. Qwen-Image-Layered and CLD leave traces of the chair and its shadow, while RevealLayer produces a blurrier ground texture. Additional results are provided in the Appendix.
    }
    \label{fig:layer_decomposition}
    \vspace{-3mm}
\end{figure*}

\section{Introduction}
\label{sec:intro} 

Recent advances in generative modeling, particularly diffusion models~\cite{peebles2023scalable, rombach2022high}, have achieved remarkable progress in image synthesis and editing ~\cite{flux-2-2025, wu2025qwen, labs2025flux}. Fine-grained image editing often requires direct control over individual objects, but a photograph records them together with their surroundings on a single image plane.
Layered representations provide this control by separating the scene into RGB background and RGB-alpha (RGBA) foreground layers. Each foreground layer stores the object's appearance in its RGB channels, and per-pixel opacity in its alpha channel. Users can then move, remove, or reuse individual objects while retaining a clean background, as shown in \autoref{fig:teaser}.

Image layer decomposition \cite{zhang2024transparent, yang2026unified, yang2025generative, Chen_2026_CVPR, Tang_2026_CVPR, wang2026reveallayer, yin2026qwen, liu2025omnipsd, pu2025art} recovers this editable representation from a single RGB image by predicting the RGBA foreground (FG) layers and an inpainted RGB background (BG) image. However, pretrained diffusion models typically use VAEs designed to encode and decode three-channel RGB images, whereas RGBA generation requires an additional alpha channel.
A common practice in layer decomposition is to train a specialized RGBA-VAE ~\cite{yin2026qwen, wang2026reveallayer, Chen_2026_CVPR, zhang2024transparent} or a separate alpha decoder~\cite{chen2026referring}. This requires an additional VAE or decoder training stage beyond adapting the diffusion backbone, increasing the cost and complexity of extending pretrained diffusion models for image-to-layer tasks.

We introduce \textbf{\ourmodel}, a diffusion-based multi-layer decomposition model built on a pretrained diffusion model whose RGB-VAE remains frozen. Given an input image and a binary mask for each object layer to extract, \ourmodel generates the corresponding RGBA foreground layers together with an inpainted background in a single sampling process. The background has all specified objects removed, along with their cast shadows and reflections.
To represent RGBA layers with an RGB-only VAE, we encode each foreground's RGB appearance and alpha matte separately through the same frozen encoder and concatenate the two latents along the channel dimension and jointly denoise transparency and appearance. After denoising, we split the latents, decode each through the original RGB decoder, and combine the outputs to form an RGBA layer. As a result, \ourmodel performs layer decomposition without training a specialized RGBA-VAE or a separate alpha decoder.

To address the scarcity of paired multi-layer training data~\cite{tudosiu2024mulan,wang2026reveallayer}, we introduce \textbf{\ourmodel{}-170k}, a synthetically generated dataset comprising 170k photorealistic scenes paired with RGBA foreground layers and clean background images. We developed an automated data generation pipeline combining scene generation, layer extraction, foreground completion, and quality control (plausibility and completeness), in order to provide a scalable way to construct high-quality layered training data. The dataset also includes amodal foreground layers for partially occluded objects, supporting both foreground extraction and completion. We empirically demonstrate that training \ourmodel on 170k images and their layers allows it to generalize from synthetic training data to real scenes through evaluation on standard real-image benchmarks.

We also show that encoding RGB and alpha through the frozen RGB-VAE allows RGBA layers to serve as inputs for the complementary task of layer fusion. Swapping the input and target roles of our training pairs, we train a fusion model that places foreground layers at user-specified locations on the background; the model produces a photorealistic composite image that preserves foreground identity while generating effects such as cast shadows and reflections.

We summarize our contributions as follows:
\begin{itemize}
    \item We propose \textbf{\ourmodel}, a multi-layer
    decomposition model that jointly predicts an inpainted
    RGB background and multiple RGBA foreground layers using the
    pretrained, frozen RGB-VAE.

    \item We introduce \textbf{\ourmodel{}-170k}, a synthetic dataset
    of 170k photorealistic images paired with
    clean backgrounds and 396k foreground layers.

    \item We demonstrate that \ourmodel generalizes from synthetic
    training scenes to real images on background
    inpainting and matting benchmarks, and show that
    the same RGBA representation and layered dataset
    support the complementary task of layer fusion.
\end{itemize}

\begin{figure*}[ht]
        \centering
        \vspace{-3mm}
        \includegraphics[width=\linewidth]{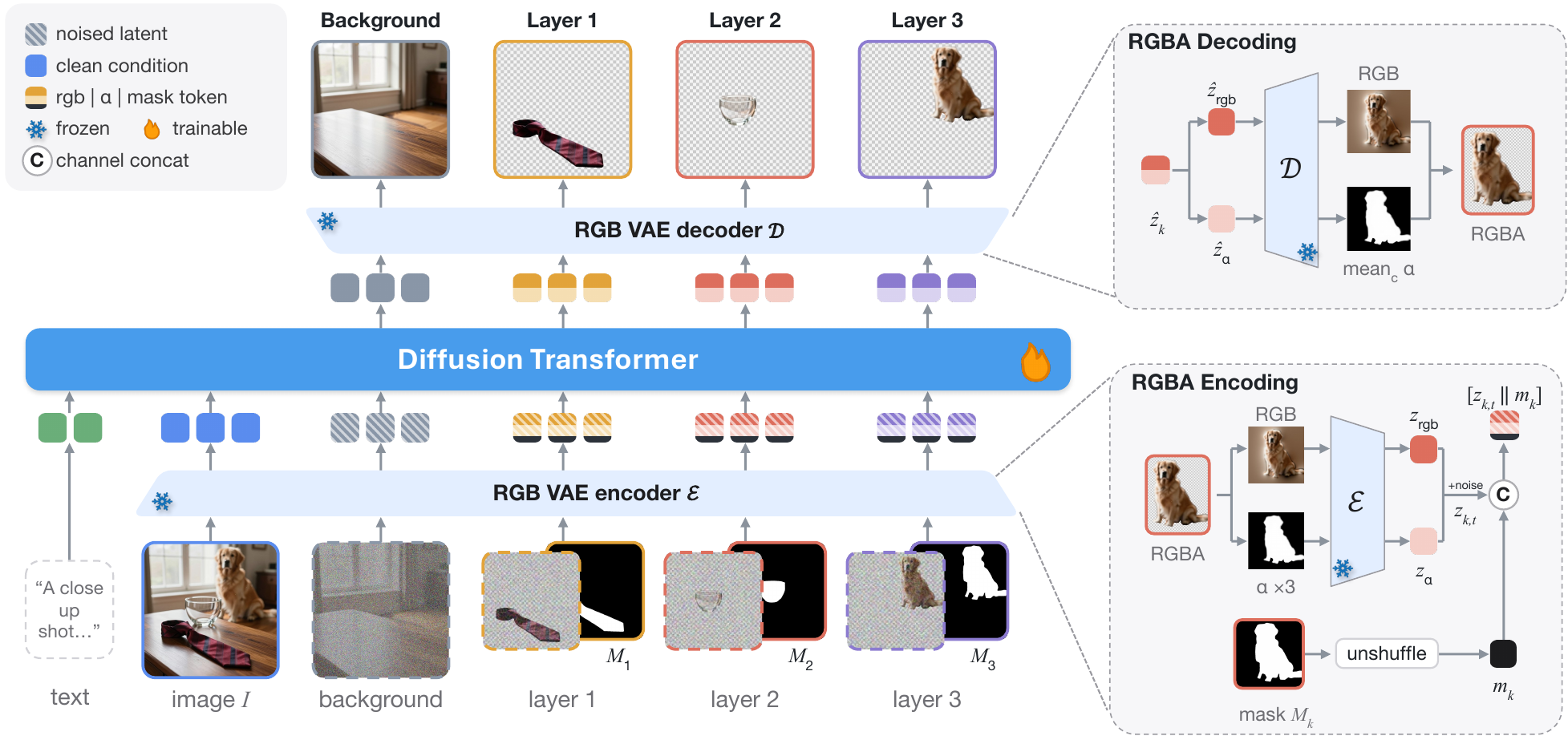}
    \caption{\small \textbf{Overview of \ourmodel.} Given an input image and object masks, a shared diffusion transformer jointly denoises the background and foreground latents to generate an inpainted RGB background and multiple RGBA layers. The frozen RGB-VAE encodes the input image and the RGB background target directly. For each foreground layer, the same encoder processes RGB and alpha separately. We concatenate their latents along the channel dimension and append pixel-unshuffled mask features to the noisy foreground latent (bottom right). After denoising, the frozen decoder reconstructs RGB and alpha separately, and we combine them into an RGBA layer (top right).
    }
   \label{fig:architecture}
    \vspace{-2mm}
\end{figure*}

%% file: sections_arxiv/2_related_works.tex
\section{Related Work}
\label{sec:related_works}

\subsection{Layer Decomposition}
Image layer decomposition recovers editable foreground and background layers from a single composite. To perform decomposition, modular image-editing pipelines typically chain detection, segmentation, matting, and inpainting,  but lack end-to-end optimization~\cite{tudosiu2024mulan}. Diffusion models can jointly recover a single foreground layer and its background~\cite{Chen_2026_CVPR, yang2025generative, chen2026referring} in a single forward pass. For multi-layer decomposition, methods either extract layers one by one \cite{suzuki2025layerd, liu2025omnipsd, zhang2024transparent} or simultaneously \cite{yin2026qwen, pu2025art, Tang_2026_CVPR, jia2026pixelart, wang2026reveallayer, he2026liwi, liu2025controllable}. \ourmodel jointly recovers multiple RGBA foregrounds and inpainted background, excluding shadows and reflections cast by objects from both. Training image-to-layer models requires high-quality layered data~\cite{yang2026unified,chen2026referring,he2026liwi}, yet few public datasets pair natural scenes with multiple RGBA foreground layers (\eg, 44k scenes in MuLAn~\cite{tudosiu2024mulan} and 100k in RevealLayer~\cite{wang2026reveallayer}). Our \ourmodel{}-170k (\cref{sec:data_generation}) takes a fully synthetic route for two reasons: generating - instead of capturing - the scenes gives control over scene semantics, and the metadata lets us guide and verify each extracted layer.

\subsection{RGBA Image Modeling}
Pretrained latent diffusion model VAEs typically encode only three-channel RGB images. To generate RGBA layers, most methods \cite{Chen_2026_CVPR, yin2026qwen, pu2025art, wang2026reveallayer, Tang_2026_CVPR, zhang2023text2layer} train a specialized transparency-focused VAE or RGBA-VAE~\cite{wang2025alphavae, dong2025wanalpha}. This requires an additional training stage to extend RGB autoencoders to RGBA latent spaces before adapting the diffusion backbone. Other layer decomposition approaches avoid training a dedicated RGBA-VAE either by training additional transparency decoders~\cite{zhang2024transparent, chen2026referring}, or by operating directly in pixel space~\cite{jia2026pixelart}. Zippo~\cite{xie2024zippo} concatenates RGB and alpha latents from a shared VAE for image matting. Trans-Adapter~\cite{dai2025transadapter} treats RGB and alpha as two frames for image inpainting, while TransPixeler~\cite{wang2025transpixeler} adds alpha tokens to a video diffusion transformer. \ourmodel represents each foreground alpha matte as a separate grayscale image and uses the same frozen RGB VAE to encode and decode RGBA images. We adapt the diffusion transformer for multi-layer decomposition without training a dedicated RGBA-VAE or a separate transparency decoder.

\subsection{Layer Fusion}
Alpha blending~\cite{porter1984compositing} composites RGBA layers onto a background using their opacity but cannot generate shadows or reflections. Gradient-domain blending~\cite{perez2003poisson} smooths object boundaries, while harmonization~\cite{cong2020dovenet, niu2023deep} adjusts foreground appearance to match the background. Diffusion-based composition inserts objects into a scene ~\cite{song2022objectstitch, lu2025does, yu2025omnipaint, wu2025qwen, chen2024anydoor, song2026insert} while layer fusion~\cite{Dalva_2026_CVPR, huang2025dreamlayer, yang2026unified, Liu_2026_CVPR} synthesizes object layers into the background, giving users precise spatial control.
In \ourmodel, we use the frozen RGB VAE and adapt the diffusion transformer to compose RGBA layers with the background.

%% file: sections_arxiv/3_methods.tex
\section{Method}
\label{sec:method}

Given an RGB image and object masks, \ourmodel jointly predicts RGBA foreground layers and an inpainted background as shown in \autoref{fig:architecture}. We first introduce our RGBA representation using a frozen RGB-VAE (\cref{sec:rgba_representation}), then describe joint multi-layer decomposition and training (\cref{sec:layer_decomposition}). Finally, we describe layer fusion for composing foreground layers into a destination background (\cref{sec:layer_fusion}).

\subsection{RGBA Representation with a Frozen RGB VAE}
\label{sec:rgba_representation}

Generating RGBA foreground layers requires predicting both an RGB image and an alpha matte, while a pretrained RGB-VAE with encoder $\mathcal{E}$ and decoder $\mathcal{D}$ operates only on three-channel images. 

\noindent\textbf{Encoding.}
Each foreground layer $L_k$ is separated into RGB $I_{rgb}$ and alpha channels. The single-channel alpha matte is replicated across three channels to create a grayscale image $I_{\alpha}$, which lies within the domain of the RGB-VAE~\cite{xie2024zippo}. Both images are encoded independently by the same frozen encoder, and their latents are concatenated along the channel dimension:

\begin{equation}
    {z}_{k} = \left[\,\mathcal{E}(I_{rgb}) \,\|\, \mathcal{E}(I_{\alpha})\,\right] \in \mathbb{R}^{2d \times h \times w}
    \label{eq:rgba_encoding}
\end{equation}

where $\Vert$ denotes channel concatenation, $d$ is the number of VAE latent channels, and $h \times w$ is the latent spatial resolution. Channel concatenation preserves the token count for each foreground RGBA image at the same resolution.
Sequence concatenation of RGB and alpha tokens would instead double the foreground token count, increasing the memory and computation required for attention.

\paragraph{Decoding.}
For each foreground layer, the diffusion model predicts a $2d$-channel latent $\hat{z}_k$ (\cref{sec:layer_decomposition}). The latent is then split into RGB and alpha halves, where each half is decoded by the frozen decoder $\mathcal{D}$, and the decoded alpha is averaged over its three channels \textit{c}:
\begin{equation}
    \hat{L}_k = \left[\,\mathcal{D}(\hat{z}_k^{\mathrm{rgb}}) \,\Vert\, \operatorname{mean}_c \mathcal{D}(\hat{z}_k^{\alpha})\,\right].
    \label{eq:rgba_decoding}
\end{equation}

\subsection{Layer Decomposition}
\label{sec:layer_decomposition}

Given an input RGB image $I_{input}$ and binary masks $\{M_k\}_{k=1}^{N}$, one for each requested foreground layer, \ourmodel jointly predicts RGBA foreground layers $\{L_k\}_{k=1}^{N}$ and an RGB background $I_{bg}$. Each foreground layer preserves the object's appearance and completes its occluded parts. The inpainted background removes the selected objects along with their cast shadows and reflections. Each foreground layer latent is represented as $z_k$ (\cref{sec:rgba_representation}), and the background image is encoded as $z_{bg}=\mathcal{E}(I_{bg})$.

\noindent\textbf{Foreground generation.}
For each foreground layer $k$, the model takes a binary mask $M_k$ as input and generates an RGBA layer. 
To enable RGBA generation, we introduce an additional pair of foreground projections, $F_{\mathrm{in}}$ and $F_{\mathrm{out}}$, by expanding the DiT's input and output projections to accommodate additional channels. $F_{\mathrm{in}}$ and $F_{\mathrm{out}}$ are initialized from their respective pretrained RGB counterparts.

Let $z_{k,t}$ be the noisy foreground latent at timestep $t$, with $d$-RGB channels and $d$-alpha channels. Following FLUX.1-Fill~\cite{flux1tools2024}, we bypass the VAE for the mask $M_k$ and use pixel unshuffling to rearrange its pixel values into channels and align it with the spatial grid of $z_{k,t}$. We concatenate these mask features with $z_{k,t}$ along the channel dimension and then patchify the result into tokens. Since objects typically occupy only part of the image, we tokenize each foreground layer only within an enclosing bounding box~\cite{pu2025art, wang2026reveallayer}. At the same patch size, this reduces the DiT input sequence length by up to 60\% relative to full-canvas foreground tokenization. The input projection $F_{\mathrm{in}}$ maps each patch to the DiT's hidden dimension, and the model uses $F_{\mathrm{out}}$ to predict only the RGB and alpha channels of each foreground layer in latent space. After sampling, the model decodes the RGB and alpha latents separately and combines them into an RGBA layer as shown in \autoref{fig:architecture}.

\noindent\textbf{Background inpainting.}
We denoise the background latent $z_{\mathrm{bg}}$ jointly with the foreground latents using the DiT's original RGB projections for the background. The resulting RGB image $I_{\mathrm{bg}}$ shows the scene with the selected objects and their cast shadows and reflections removed.

\noindent\textbf{Multi-layer decomposition.}
We concatenate the input-image tokens, noisy background, and foreground tokens from all $N$ layers, along with any text tokens, into a single sequence for joint attention in the DiT. RoPE \cite{su2024roformer} encodes each cropped layer to its position on the full canvas, and a per-layer offset distinguishes tokens of different layers.

We use rectified flow training with a shared timestep for the background and all foreground layers. The model jointly predicts their velocities, with target $v=\epsilon-z$ for each clean latent $z$ and noise sample $\epsilon\sim\mathcal{N}(0,I)$. 
For background image, we use the standard flow-matching loss
$\mathcal{L}_{\mathrm{bg}} =\operatorname{MSE}(\hat{v}_{\mathrm{bg}},v_{\mathrm{bg}})$. 
For each foreground layer, we combine flow matching over the RGB and alpha latents with an additional image-space alpha supervision, adapted from~\cite{shi2026edit2perceive, yao2024vitmatte}, to improve transparency predictions:
\begin{equation}
    \mathcal{L}_{\mathrm{fg}}^k
    =
    \operatorname{MSE}(\hat{v}_k,v_k)
    +
    \lambda_{\alpha}\mathcal{L}_{\alpha}^k.
    \label{eq:foreground_loss}
\end{equation}
The foreground mean squared error (MSE) gives equal weight to RGB and alpha by averaging over all \(2d\) velocity channels and all spatial positions. The alpha loss $\mathcal{L}_{\alpha}^k$ supervises only the $d$ alpha matte channels.
The complete decomposition objective combines the background loss with the mean foreground loss over $N$ layers:

\begin{equation}
    \mathcal{L}_{\mathrm{decomp}}
    =
    \lambda_{\mathrm{bg}}\mathcal{L}_{\mathrm{bg}}
    +
    \lambda_{\mathrm{fg}}
    \frac{1}{N}
    \sum_{k=1}^{N}\mathcal{L}_{\mathrm{fg}}^k.
    \label{eq:decomposition_loss}
\end{equation}

\noindent\textbf{Progressive training.}
We train \ourmodel in two stages. 

\textbf{Stage~1 (Image to Multi-RGBA)} trains a decomposition LoRA together with $F_{\mathrm{in}}$ and $F_{\mathrm{out}}$. The model learns to jointly predict an inpainted background image and multiple foreground layers, and accounts for most of the training. 

\textbf{Stage~2 (Amodal Refinement)} briefly fine-tunes only the LoRA on an occlusion-heavy subset with complete foreground targets (\cref{sec:data_generation}) to improve the model's ability to reconstruct occluded object parts in each foreground layer.

\noindent Additional training details are provided in the Appendix.

\subsection{Layer Fusion}
\label{sec:layer_fusion}
Given an image and user-positioned RGBA foreground layers, the goal of layer fusion is to generate a harmonized RGB composite image that preserves each layer's identity and placement while synthesizing scene effects such as cast shadows and reflections. This is the complementary task of layer decomposition (\cref{sec:layer_decomposition}): the input foreground layers are encoded as in \cref{sec:rgba_representation}, and the RGB background serves as clean input, while the original composite is the noised target. We train a separate fusion LoRA together with $F_{\mathrm{in}}$, supervised by the flow-matching loss over the entire image, $\mathcal{L}_{\mathrm{fusion}}=\mathrm{MSE}(\hat{v}_I, v_I)$. 

%% file: sections_arxiv/4_data_generation.tex
\section{Layered Data Generation}
\label{sec:data_generation}

\begin{figure}[t]
    \centering
    \includegraphics[width=\linewidth]{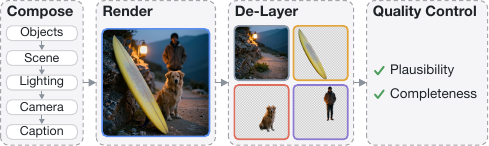}
    \caption{Overview of synthetic layered data generation pipeline.}
    \label{fig:data_pipeline}
    \vspace{-4mm}
\end{figure}

We introduce \textbf{\ourmodel{}-170k}, a synthetic dataset of 170k training examples and 396k RGBA foreground layers. Each example pairs an RGB image with a clean background and up to five object layers and their masks (\autoref{fig:data_pipeline}). To generate a scene, we sample objects from COCO classes~\cite{lin2014microsoft} and use Gemma 4~\cite{team2026gemma} to write a short caption describing their appearance and placement. We then upsample the caption with different lighting and camera angles and use the resulting prompt with Z-Image-Turbo~\cite{team2025zimage} to render images.

For delayering, we detect objects using RF-DETR~\cite{robinson2026rf}, use their bounding boxes to prompt SAM~2.1~\cite{ravi2025sam} to obtain object masks, and order the layers by depth using Depth Anything V2~\cite{yang2024depth}. Next, we use OmniPaint~\cite{yu2025omnipaint} to remove all selected objects in one pass and get a clean background image. To extract each foreground, we combine the alpha matte from Edit2Perceive~\cite{shi2026edit2perceive} with the corresponding RGB image to form an RGBA layer.
To obtain amodal layers for occluded objects, we add a completion step before matting. We use OmniPaint to remove objects in front of the target and inpaint its hidden regions, then extract the completed object as an RGBA layer. We select approximately 150k scenes for Stage~1 training and 20k occlusion-heavy scenes for Stage~2 refinement.

For quality control, we leverage scene metadata to verify extracted layers. We use Gemma to assess the completeness of amodal foreground layers and flag any residual objects or hallucinations in the inpainted background image. We also introduce \textbf{\ourmodel-bench}, a manually curated benchmark for multi-layer decomposition comprising 218 held-out scenes with 509 foreground layers. Additional details are provided in the Appendix.

%% file: sections_arxiv/5_results.tex
\section{Experimental Results}
\label{sec:experiments}

\input{tables/bg_inpainting}
\input{tables/matting}

\input{tables/multi-layer-bench}

\begin{figure*}[h]
        \centering
        \includegraphics[width=\linewidth]{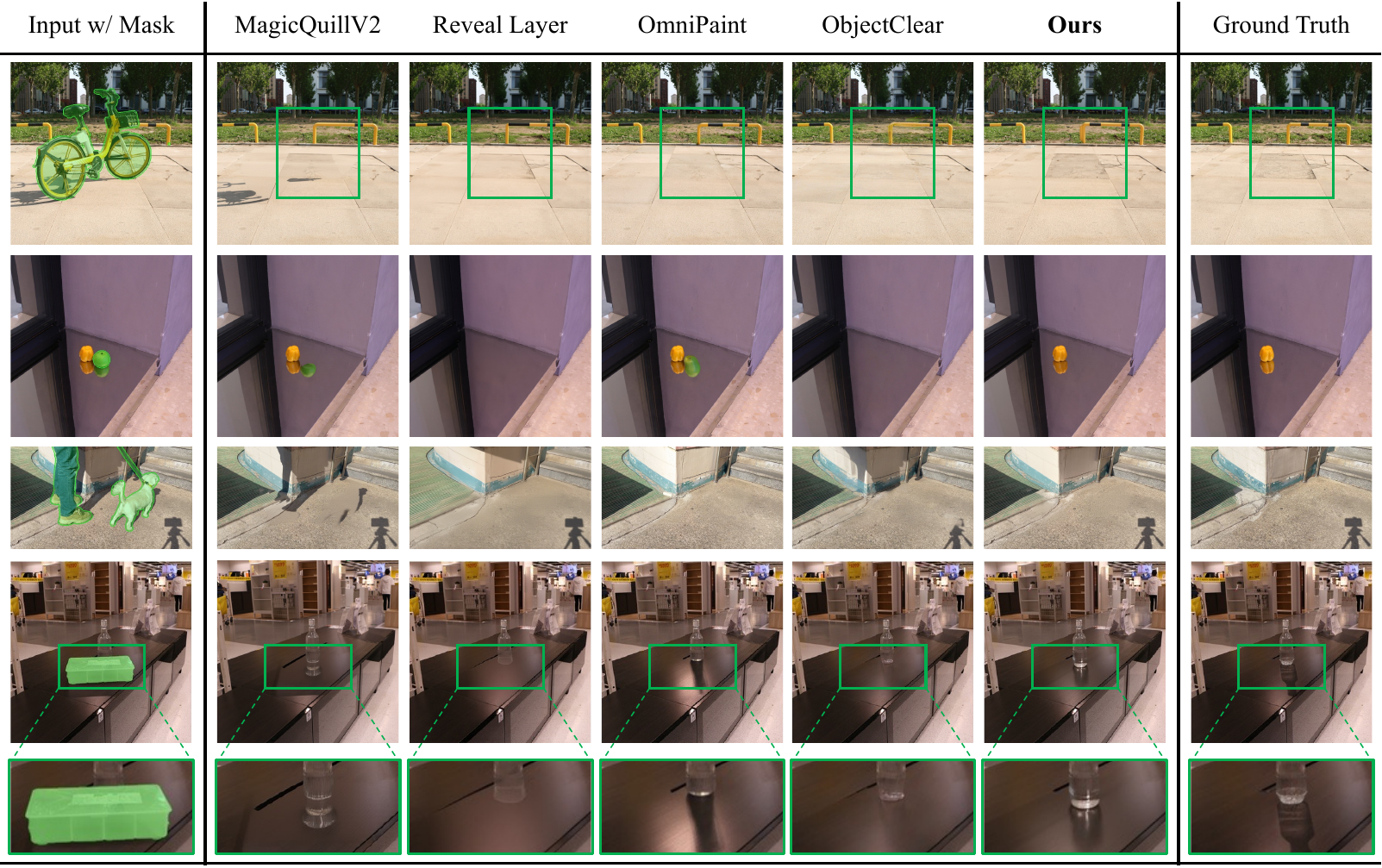}
    \caption{\textbf{Qualitative Results for Background Inpainting}. 
    \ourmodel removes the bicycle and its shadows while generating the yellow-and-black railing and pavement more accurately, and reconstructs the bottle and generates realistic shadow/glare when removing the box.}
    \label{fig:bg_inpainting}
\end{figure*}

\input{tables/omnipaint_bench_fusion}

\subsection{Experimental Setup}
\label{subsec:exp_setup}

\noindent\textbf{Implementation Details.} \ourmodel builds on FLUX.2 [klein] 9B-base \cite{flux-2-2025} rectified-flow transformer, with a frozen VAE. For layer decomposition, we train a LoRA adapter of rank 128 across the transformer’s attention and MLP layers, together with the expanded input and output projections $F_{\mathrm{in}}$ and $F_{\mathrm{out}}$, which are initialized from their respective pretrained weights. We trained the model at $1024~\times~1024$ resolution with up to $N=5$ foreground layers per sample. We randomly coarsen, dilate, or erode the conditioning mask while training to improve robustness. In Stage~1, we train for 18,000 iterations on eight H100 GPUs with a global batch size of 8. We use AdamW with a 300-step warmup followed by a constant learning rate of $7{\times}10^{-5}$. Stage~2 fine-tunes only the LoRA for 300 iterations at $1{\times}10^{-5}$, about 2\% of the total iterations. We set $\lambda_{bg} = \lambda_{fg} = 0.5$, $\lambda_{{\alpha}}=0.25$. Layer fusion is trained using similar hyperparameters. Additional implementation details are provided in the Appendix.

\noindent\textbf{Evaluation Datasets.} 
We evaluate background reconstruction on four real-world benchmarks: three object removal datasets, OBER-Test \cite{zhao2026precise}, OmniPaint-Bench \cite{yu2025omnipaint} and RORD-Test \cite{Sagong2022RORDAR} and one layer decomposition benchmark, RevealLayerBench \cite{wang2026reveallayer}. We report PSNR and SSIM for reconstruction fidelity and LPIPS and FID for perceptual and distributional agreement. We use \ourmodel{}-bench for multi-layer decomposition and measure foreground transparency on three matting benchmarks, AM-2K~\cite{li2022bridging}, P3M-500-NP~\cite{li2021privacy}, and AIM-500~\cite{li2021deep}. For matting, we merge the trimap's known foreground and unknown regions into a coarse binary input mask for \ourmodel and report MSE, MAD, SAD, gradient error (Grad.), and connectivity error (Conn). We report published matting scores where available and run the baselines for the remaining model--benchmark pairs. Layer fusion is evaluated on OmniPaint-Bench where foregrounds are extracted using Edit2Perceive matting. We report results at each dataset's native resolution and run \ourmodel with 28 sampling steps and a fixed task prompt.

\subsection{Results}
\label{sec:results}

\ourmodel supports both layer decomposition and fusion. 
A single decomposition model performs background inpainting and foreground extraction, while a separate LoRA handles fusion. Across eight benchmarks, \ourmodel achieves state-of-the-art performance in most comparisons with image-to-layer models and task-specific methods for inpainting, matting, and object insertion.

\noindent\textbf{Background inpainting.}
We compare \ourmodel with object-removal and inpainting methods, as well as layer-decomposition and editing models, on natural scenes with one or more selected objects.
As shown in \autoref{tab:bg_inpainting}, \ourmodel achieves the highest SSIM and lowest FID across all four benchmarks and leads on all four metrics on OBER-Test and RevealLayerBench, indicating stronger structural and perceptual fidelity to the reference backgrounds, with the lowest LPIPS on three benchmarks and nearly matches MagicQuillV2 on RORD-Test (0.0900 vs.~0.0899).
This highlights strong background inpainting even when jointly predicting foreground and background layers. \autoref{fig:bg_inpainting} qualitatively shows removal of the selected objects and their associated effects while preserving the surrounding scene. \ourmodel only removes the green apple (row 2) along with its reflections, reconstructs the occluded bottle, and generates realistic shadow/glare when removing the box.

\noindent\textbf{Foreground extraction.}
We evaluate \ourmodel's foreground alpha matte accuracy against dedicated matting models and the layer-decomposition method RevealLayer on three real-image matting benchmarks. \autoref{tab:matting_benchmarks} shows that \ourmodel achieves the best overall average rank (1.47), followed by Edit2Perceive (2.00), a diffusion-based image-matting model, and outperforms RevealLayer across all metrics. It achieves the lowest SAD on all three benchmarks and the lowest MSE and MAD on both AM-2K and P3M-500-NP. These results show that \ourmodel achieves strong matting results on real images when trained only for layer decomposition on synthetic data with the RGB VAE frozen.
\autoref{fig:layer_decomposition} illustrates that \ourmodel preserves foreground transparency and fine object details. The extracted glass retains its transparency without its cast shadow, while RevealLayer missed the black support strip on the cart and also the green chair's leg stoppers during extraction.

\noindent\textbf{Multi-layer Decomposition.}
We evaluate background and foreground generation on \ourmodel-bench. For foreground evaluations, we follow the same evaluation protocol as RevealLayer~\cite{wang2026reveallayer}. \autoref{tab:synthetic_layer_decomposition} shows that \ourmodel outperforms RevealLayer across all eight metrics for the more complex multilayer decomposition. The gains extend to both background inpainting and foreground extraction, where the background PSNR increases from 24.03 to 29.00, while foreground LPIPS decreases by 45\% and SoftIoU increases from 0.917 to 0.944, indicating better foreground appearance and alpha overlap. Additional results on RevealLayerBench are provided in the Appendix.

\begin{figure}[t]
        \centering
        \includegraphics[width=1\linewidth]{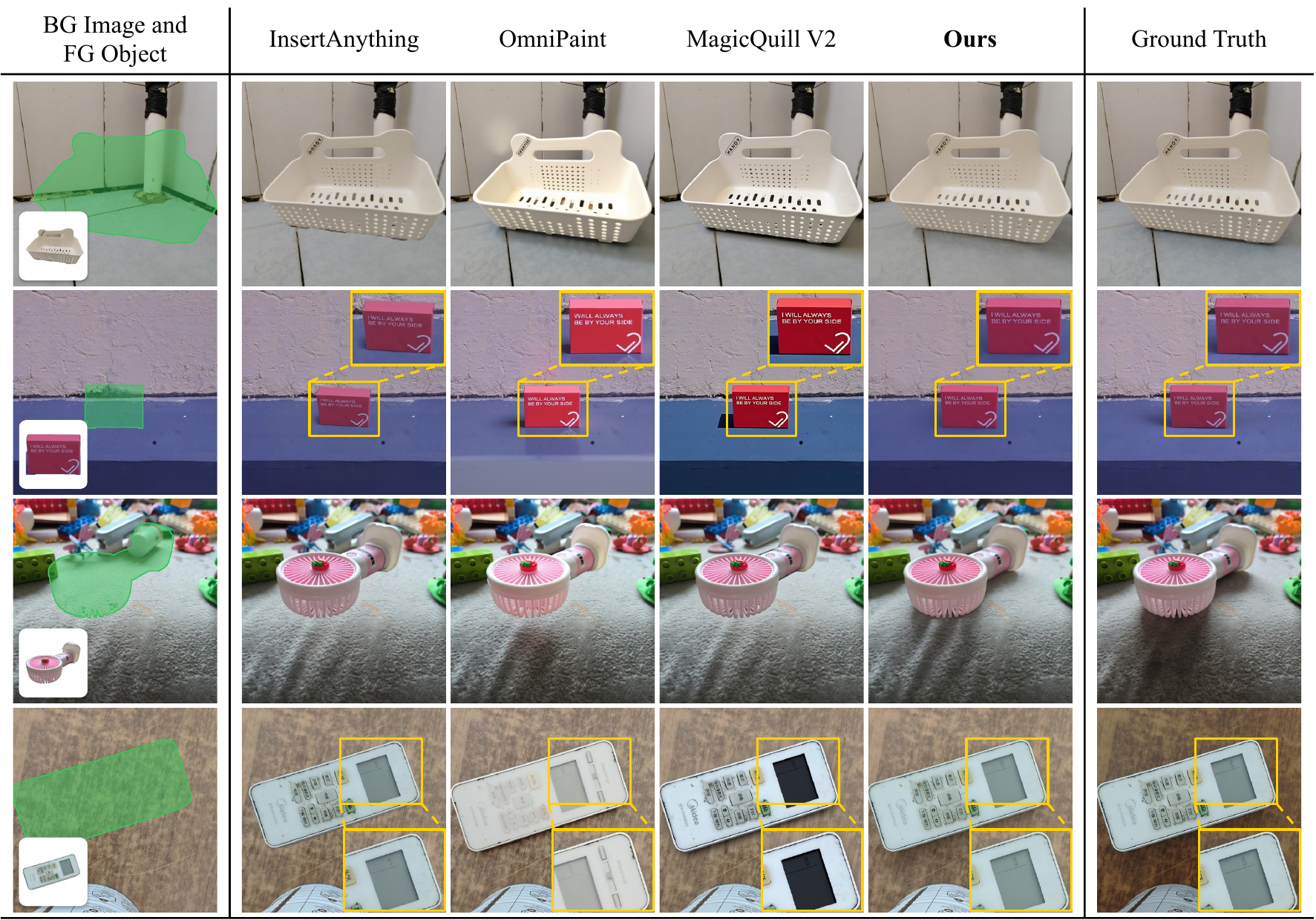}
    \caption{\small \textbf{Qualitative comparison of layer fusion.} Given a foreground object and its target location, \ourmodel fuses it into the scene while preserving the object's identity and fine details, such as text, and also generates scene effects such as fan's cast shadow.}
    \label{fig:fusion_examples}
    \vspace{-7pt}
\end{figure}

\paragraph{Layer fusion.}
We evaluate layer fusion on OmniPaint-Bench against object-insertion methods and the layer-fusion model MagicQuill-v2. We extract each foreground with Edit2Perceive matting and give all methods the same input foreground, allowing us to compare fusion quality directly. \autoref{tab:omnipaint_single_layer_fusion} shows that \ourmodel achieves the best results for both object identity preservation and image quality. Compared with MagicQuill-v2, the strongest baseline, \ourmodel improves DINOv2 object similarity from 0.9712 to 0.9890 and reduces LPIPS by 28.5\%. \autoref{fig:fusion_examples} shows that \ourmodel preserves the object’s identity and fine details such as text on the inserted objects while generating shadows. These results show that frozen RGB-VAE representations and layered training data used for decomposition can also support RGBA-conditioned layer fusion.

\subsection{Ablations}
\label{sec:ablations}

\begin{figure}[t]
        \centering
        \includegraphics[width=1\linewidth]{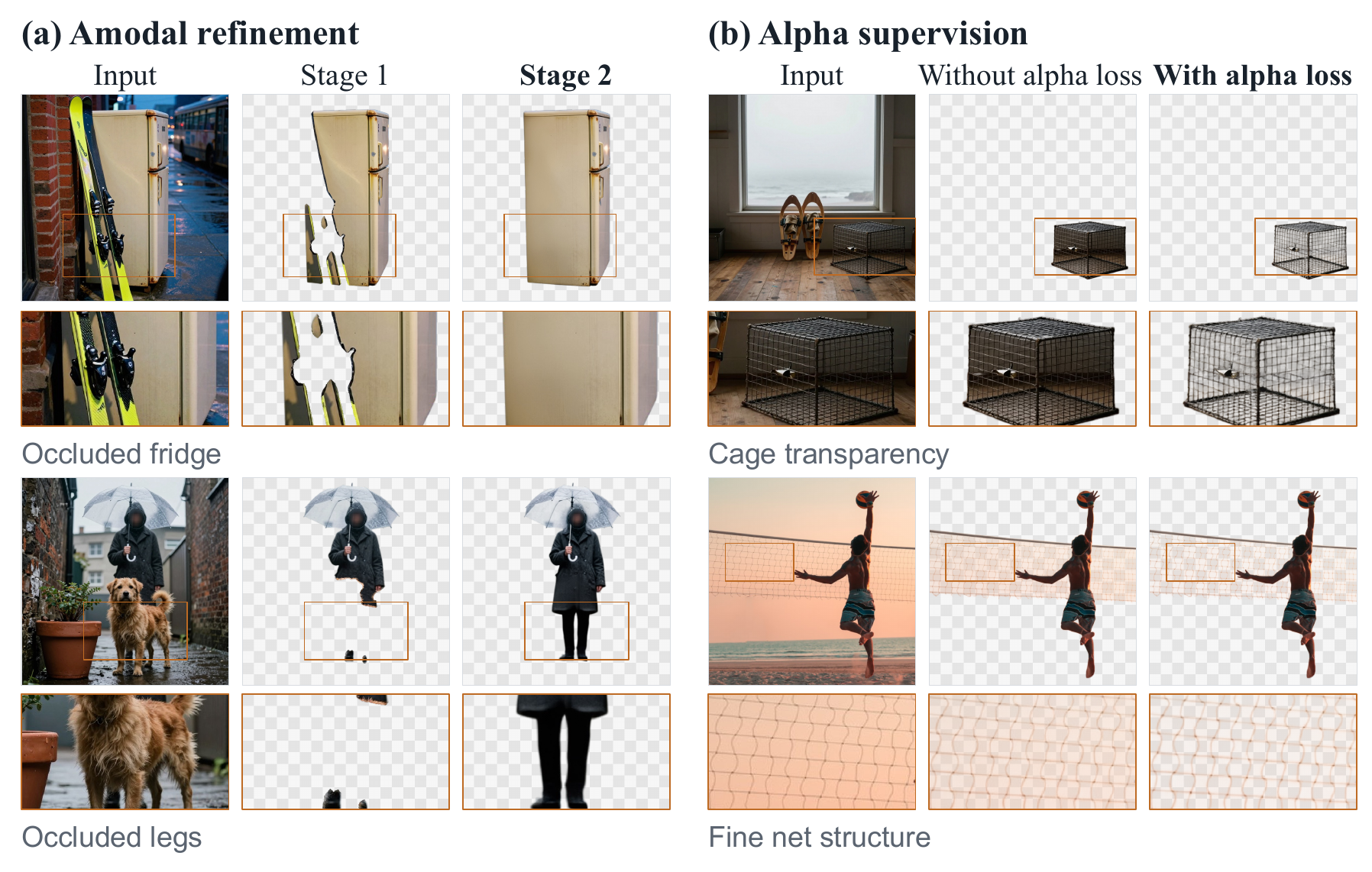}
        \vspace{-5mm}
    \caption{\small
    \textbf{(a) Effect of amodal refinement.} Compared with Stage 1, Stage 2 produces more complete foreground structures, such as the partially occluded person's legs. 
    \textbf{(b) Effect of alpha-loss supervision on FG extraction.} The alpha loss improves foreground extraction by preserving boundary details, such as in cage and volleyball net extraction, while removing the visible background.}
    \label{fig:abl_training_loss}
\end{figure}

\noindent\textbf{Effect of Progressive Training.}
\autoref{fig:abl_training_loss}(a) shows that Stage~2 amodal refinement helps complete occluded regions of the person's legs and refrigerator that Stage~1 leaves missing or fragmented. We evaluate completion on 37 foreground layers in \ourmodel{}-bench having $>10\%$ of the object area occluded. \autoref{tab:amodal_results} shows full-object mIoU improves from 0.791 to 0.919, with a larger gain in occluded regions, where mIoU-inv~\cite{zhan2024amodal} rises from 0.204 to 0.734.

\input{tables/ablation_amodal}

\noindent\textbf{Effect of Alpha loss.}
\autoref{fig:abl_training_loss}(b) highlights improvements in foreground extraction with alpha loss supervision, which helps preserve fine foreground structures, \eg, cage wires and volleyball net, while removing the background visible through their openings. Additional results in the appendix show that the alpha loss reduces all five matting errors on AIM-500, lowering SAD from 32.7 to 28.7 while maintaining comparable background inpainting performance.

\noindent\textbf{Additional ablation results} are provided in the Appendix, including a comparison of our frozen RGB VAE with RGBA-VAE baselines on RGBA round-trip reconstruction.

%% file: tables/bg_inpainting.tex
\begin{table*}[ht]
\centering
\caption{\textbf{Background Inpainting Results.}
We evaluate on four real-world datasets and compare with object removal/background inpainting methods and also layer editing/decomposition methods.
For ObjectClear*, the reported metrics exclude the post-processing step involving background blending with the original image following ~\cite{wang2026reveallayer}.
Best results are \textbf{bolded} and second-best results are
\underline{underlined}.
}
\label{tab:bg_inpainting}
\vspace{-1mm}

\footnotesize
\setlength{\tabcolsep}{2.0pt}
\renewcommand{\arraystretch}{1.15}

\resizebox{\textwidth}{!}{%
\begin{tabular}{l c|cccc|cccc|cccc|cccc}
\toprule

\multirow{2}{*}{\textbf{Model}}
& \multirow{2}{*}{\textbf{Source}}
& \multicolumn{4}{c|}{\textbf{OBER-Test}}
& \multicolumn{4}{c|}{\textbf{RevealLayerBench}}
& \multicolumn{4}{c|}{\textbf{OmniPaint-Bench}}
& \multicolumn{4}{c}{\textbf{RORD-Test}} \\

\cmidrule(lr){3-6}
\cmidrule(lr){7-10}
\cmidrule(lr){11-14}
\cmidrule(lr){15-18}

&
& \textbf{PSNR} $\uparrow$
& \textbf{SSIM} $\uparrow$
& \textbf{LPIPS} $\downarrow$
& \textbf{FID} $\downarrow$

& \textbf{PSNR} $\uparrow$
& \textbf{SSIM} $\uparrow$
& \textbf{LPIPS} $\downarrow$
& \textbf{FID} $\downarrow$

& \textbf{PSNR} $\uparrow$
& \textbf{SSIM} $\uparrow$
& \textbf{LPIPS} $\downarrow$
& \textbf{FID} $\downarrow$

& \textbf{PSNR} $\uparrow$
& \textbf{SSIM} $\uparrow$
& \textbf{LPIPS} $\downarrow$
& \textbf{FID} $\downarrow$ \\

\midrule
\rowcolor{gray!12}
\multicolumn{18}{c}{
\textit{Object Removal / Inpainting Models}
} \\

FLUX1-Fill \cite{flux1tools2024}
& {\scriptsize }
& 22.07 & 0.7885 & 0.1569 & 125.41
& 17.30 & 0.7806 & 0.2555 & 165.24
& 19.26 & 0.7935 & 0.2024 & 118.06
& 20.50 & 0.7604 & 0.1583 & 78.71 \\

OmniPaint \cite{yu2025omnipaint}
& {\scriptsize ICCV'25}
& 29.06 & 0.8592 & \underline{0.0522} & \underline{20.86}
& 24.34 & 0.8397 & 0.1454 & 61.64
& 23.82 & 0.8256 & 0.1434 & \underline{35.33}
& 23.34 & 0.7847 & 0.1088 & \underline{19.07} \\

ObjectClear* \cite{zhao2026precise}
& {\scriptsize CVPR'26}
& 27.16 & 0.7499 & 0.0852 & 30.26
& 23.53 & 0.7704 & 0.2104 & 55.28
& 23.77 & 0.7506 & 0.2617 & 42.46
& 23.20 & 0.6578 & 0.1834 & 21.70 \\

\rowcolor{gray!12}
\multicolumn{18}{c}{
\textit{Layer Decomposition / Editing  Models}
} \\

LayerDiffuse \cite{zhang2024transparent}
& {\scriptsize SIGGRAPH'24}
& 19.12 & 0.7743 & 0.2008 & 96.69
& 16.64 & 0.7440 & 0.3266 & 134.83
& 20.21 & 0.7478 & 0.2574 & 90.42
& 18.84 & 0.6584 & 0.2704 & 47.43 \\

CLD \cite{liu2025controllable}
& {\scriptsize arXiv'25}
& 22.87 & 0.7313 & 0.2205 & 93.29
& 21.33 & 0.8234 & 0.1983 & 95.56
& 22.75 & 0.8006 & 0.2270 & 68.71
& 21.71 & 0.6731 & 0.2457 & 46.72 \\

LayerD \cite{suzuki2025layerd}
& {\scriptsize ICCV'25}
& 21.90 & 0.9034 & 0.1373 & 125.77
& 15.40 & 0.7580 & 0.3193 & 183.21
& 19.66 & 0.8151 & 0.2006 & 121.54
& 19.78 & 0.8692 & 0.1504 & 115.10 \\

MagicQuill V2 \cite{Liu_2026_CVPR}
& {\scriptsize CVPR'26}
& 28.45 & \underline{0.9423} & 0.0587 & 50.09
& 23.66 & \underline{0.8492} & \underline{0.1435} & 74.27
& 24.29 & \underline{0.8380} & \underline{0.1414} & 43.66
& \textbf{26.05} & \underline{0.8711} & \textbf{0.0899} & 19.22 \\

Qwen-Image-Layered \cite{yin2026qwen}
& {\scriptsize CVPR'26}
& 22.50 & 0.8822 & 0.1510 & 106.98
& 16.64 & 0.7741 & 0.2912 & 157.84
& 20.09 & 0.7910 & 0.2518 & 118.77
& 20.55 & 0.8071 & 0.1862 & 76.11 \\

Reveal Layer \cite{wang2026reveallayer}
& {\scriptsize ICML'26}
& \underline{30.41} & 0.9151 & 0.0678 & 26.17
& \underline{25.58} & 0.8416 & 0.1494 & \underline{54.25}
& \textbf{24.74} & 0.8156 & 0.2001 & 52.08
& 20.14 & 0.5509 & 0.2883 & 37.54 \\

\cmidrule(lr){1-18}

\textbf{\ourmodel (Ours)}
& {\scriptsize }
& \textbf{31.13} & \textbf{0.9488} & \textbf{0.0399} & \textbf{18.49}
& \textbf{25.83} & \textbf{0.8616} & \textbf{0.1206} & \textbf{45.34}
& \underline{24.61} & \textbf{0.8426} & \textbf{0.1372} & \textbf{32.50}
& \underline{25.66} & \textbf{0.8726} & \underline{0.0900} & \textbf{18.31} \\

\bottomrule
\end{tabular}%
}
\end{table*}

%% file: tables/matting.tex
\begin{table*}[t]
    \centering
    \caption{
    \textbf{Foreground Matting Results}. We show results on three matting datasets AM-2K, P3M-500-NP, and AIM-500.
    Average rank is computed across all three benchmarks.
    }
    \label{tab:matting_benchmarks}
    \vspace{-1mm}

    \footnotesize
    \setlength{\tabcolsep}{2.3pt}
    \renewcommand{\arraystretch}{1.1}

    \resizebox{\textwidth}{!}{%
    \begin{tabular}{c|l|ccccc|ccccc|ccccc|c}
    \toprule

    \multirow{2}{*}{\textbf{Type}}
    & \multicolumn{1}{c|}{\multirow{2}{*}{\textbf{Method}}}
    & \multicolumn{5}{c|}{\textbf{AM-2K}}
    & \multicolumn{5}{c|}{\textbf{P3M-500-NP}}
    & \multicolumn{5}{c|}{\textbf{AIM-500}}
    & \multirow{2}{*}{\shortstack{\textbf{Avg.}\\\textbf{Rank $\downarrow$}}} \\

    \cmidrule(lr){3-7}
    \cmidrule(lr){8-12}
    \cmidrule(lr){13-17}

    &
    & \textbf{MSE$\downarrow$}
    & \textbf{MAD$\downarrow$}
    & \textbf{SAD$\downarrow$}
    & \textbf{Grad$\downarrow$}
    & \textbf{Conn$\downarrow$}

    & \textbf{MSE$\downarrow$}
    & \textbf{MAD$\downarrow$}
    & \textbf{SAD$\downarrow$}
    & \textbf{Grad$\downarrow$}
    & \textbf{Conn$\downarrow$}

    & \textbf{MSE$\downarrow$}
    & \textbf{MAD$\downarrow$}
    & \textbf{SAD$\downarrow$}
    & \textbf{Grad$\downarrow$}
    & \textbf{Conn$\downarrow$}
    & \\

    \midrule

    \multirow{6}{*}{%
    \rotatebox[origin=c]{90}{%
    \scriptsize\textbf{Image Matting}}}

    & MAM \cite{li2024matting}
    & 0.060 & 0.081 & 141.6 & 22.5 & 31.5
    & 0.087 & 0.116 & 207.5 & 29.4 & 43.5
    & 0.075 & 0.108 & 186.5 & 37.5 & 40.4
    & 7.87 \\

    & MatAny \cite{yao2024matte}
    & 0.012 & 0.019 & 32.2 & 15.7 & 20.4
    & 0.029 & 0.034 & 57.3 & 25.9 & 16.0
    & 0.043 & 0.052 & 87.0 & 33.4 & 25.4
    & 6.33 \\

    & SmartMatting \cite{10656908}
    & 0.030 & 0.037 & 62.6 & 33.8 & 15.9
    & 0.024 & 0.029 & 50.5 & 28.5 & 19.6
    & 0.030 & 0.039 & 66.3 & 46.6 & 18.8
    & 6.33 \\

    & LiteSDMatte \cite{huang2025sdmatte}
    & 0.009 & 0.016 & 27.5 & 13.6 & 17.7
    & 0.012 & 0.017 & 29.9 & 16.6 & 21.8
    & 0.011 & 0.021 & 34.4 & 24.3 & 20.0
    & 4.67 \\

    & SDMatte \cite{huang2025sdmatte}
    & 0.006 & \underline{0.010} & 17.5 & 13.2 & 10.9
    & 0.013 & 0.018 & 32.0 & 20.4 & 20.8
    & 0.011 & \underline{0.019} & 31.8 & 26.8 & \underline{17.5}
    & 3.80 \\

    & Edit2Perceive \cite{shi2026edit2perceive}
    & \underline{0.004} & 0.012 & 20.4 & \textbf{9.6} & \textbf{9.9}
    & \underline{0.003} & 0.011 & 19.4 & \textbf{13.2} & \underline{10.2}
    & \textbf{0.006} & \textbf{0.017} & \underline{29.1} & \textbf{18.2} & \textbf{15.7}
    & \underline{2.00} \\

    \midrule

    \multirow{2}{*}{%
    \rotatebox[origin=c]{90}{%
    \scriptsize\textbf{\shortstack{Layer\\Decomp.}}}}

    & RevealLayer \cite{wang2026reveallayer}
    & \underline{0.004} & \underline{0.010} & \underline{16.4} & 19.8 & 14.6
    & 0.004 & \underline{0.009} & \underline{15.2} & 20.6 & 13.7
    & 0.011 & 0.020 & 32.4 & 29.5 & 17.8
    & 3.53 \\

    \cmidrule(lr){2-18}

    & \textbf{\ourmodel (Ours)}
    & \textbf{0.003} & \textbf{0.008} & \textbf{13.8} & \underline{11.1} & \underline{10.0}
    & \textbf{0.002} & \textbf{0.007} & \textbf{12.6} & \underline{14.0} & \textbf{9.3}
    & \underline{0.008} & \textbf{0.017} & \textbf{28.7} & \underline{18.7} & \underline{17.5}
    & \textbf{1.47} \\

    \bottomrule
    \end{tabular}%
    }
    \vspace{-2mm}
\end{table*}

%% file: tables/multi-layer-bench.tex
\begin{table}[t]
    \centering
    \footnotesize
    \setlength{\tabcolsep}{6pt}
    \captionsetup[subtable]{skip=1pt, font=footnotesize}
    \caption{Multi-layer decomposition results on \ourmodel-bench.}
    \vspace{-4pt}
    \label{tab:synthetic_layer_decomposition}

    \begin{subtable}{\columnwidth}
        \centering
        \caption{Background inpainting}
        \label{tab:synthetic_bg}
        \begin{tabular}{lcccc}
        \toprule
        \textbf{Method} & \textbf{PSNR$\uparrow$} & \textbf{SSIM$\uparrow$} & \textbf{LPIPS$\downarrow$} & \textbf{FID$\downarrow$} \\
        \midrule
        RevealLayer~\cite{wang2026reveallayer} & 24.03 & 0.8587 & 0.1469 & 54.71 \\
        \textbf{\ourmodel (Ours)} & \textbf{29.00} & \textbf{0.9294} & \textbf{0.0704} & \textbf{25.68} \\
        \bottomrule
        \end{tabular}
    \end{subtable}

    \vspace{1mm}

    \begin{subtable}{\columnwidth}
        \centering
        \caption{Foreground extraction}
        \label{tab:synthetic_fg}
        \begin{tabular}{lcccc}
        \toprule
        \textbf{Method} & \textbf{PSNR$\uparrow$} & \textbf{LPIPS$\downarrow$} & \textbf{FID$\downarrow$} & \textbf{SoftIoU$\uparrow$} \\
        \midrule
        RevealLayer~\cite{wang2026reveallayer} & 30.99 & 0.0211 & 19.65 & 0.917 \\
        \textbf{\ourmodel (Ours)} & \textbf{33.78} & \textbf{0.0117} & \textbf{12.07} & \textbf{0.944} \\
        \bottomrule
        \end{tabular}
    \end{subtable}
    \vspace{-5pt}
    
\end{table}

%% file: tables/omnipaint_bench_fusion.tex
\begin{table*}[h]
\centering
\caption{
\textbf{Single-Layer Fusion Evaluation.}
We evaluate object identity preservation and image quality on OmniPaint-Bench.
}
\vspace{-2.5mm}
\label{tab:omnipaint_single_layer_fusion}

\footnotesize
\setlength{\tabcolsep}{4.5pt}
\renewcommand{\arraystretch}{1.05}

\begin{tabular}{c|l|cccc|cccc}
\toprule

\multirow{2}{*}{\textbf{Type}}
& \multicolumn{1}{c|}{\multirow{2}{*}{\textbf{Model}}}
& \multicolumn{4}{c|}{\textbf{Object Identity Preservation}}
& \multicolumn{4}{c}{\textbf{Image Quality}} \\

\cmidrule(lr){3-6}
\cmidrule(lr){7-10}

&
& \textbf{CLIP-I $\uparrow$}
& \textbf{DINOv2 $\uparrow$}
& \textbf{CUTE $\uparrow$}
& \textbf{DreamSim $\downarrow$}
& \textbf{PSNR $\uparrow$}
& \textbf{SSIM $\uparrow$}
& \textbf{LPIPS $\downarrow$}
& \textbf{FID $\downarrow$} \\

\midrule

\multirow{3}{*}{%
\rotatebox[origin=c]{90}{%
\scriptsize\textbf{\shortstack{Object\\Insertion}}}}

& Qwen-Image Edit-Plus \cite{wu2025qwen}
& 0.8596  & 0.5995 & 0.6521 & 0.3010
& 14.15  & 0.6457 & 0.5014 & 115.59 \\

& FLUX.2-Klein-9B \cite{flux-2-2025}
& 0.8337 & 0.5445 & 0.6442 & 0.3455
& 19.24  & 0.7844 & 0.2336 & 65.40 \\

& OmniPaint \cite{yu2025omnipaint}
& 0.9472 & 0.9024 & 0.9383 & 0.1043
& 20.69  & 0.8018 & 0.1539 & 42.18 \\

& InsertAnything \cite{song2026insert}
& 0.9553 & 0.9105 & 0.9450 & 0.0600
& 23.32  & 0.8327 & 0.1491 & 30.40  \\

\midrule

\multirow{2}{*}{%
\rotatebox[origin=c]{90}{%
\scriptsize\textbf{\shortstack{Layer\\Editing}}}}

& MagicQuill V2 \cite{Liu_2026_CVPR}
& \underline{0.9818} & \underline{0.9712} & \underline{0.9806} & \underline{0.0282}
& \underline{24.59} & \underline{0.8433} & \underline{0.1319} & \underline{27.92} \\

\cmidrule(lr){2-10}

& \textbf{\ourmodel (Ours)}
& \textbf{0.9907} & \textbf{0.9890} & \textbf{0.9916} & \textbf{0.0090}
& \textbf{27.21} & \textbf{0.8813} & \textbf{0.0943} & \textbf{16.96} \\

\bottomrule
\end{tabular}
\vspace{-3mm}

\end{table*}

%% file: tables/ablation_amodal.tex
\begin{table}[t]
\centering
\footnotesize
\setlength{\tabcolsep}{4pt}
\caption{\small \textbf{Amodal foreground completion.} We evaluate mask overlap and foreground image quality on 37 foreground layers where more than 10\% of the object's area is occluded.}  
\label{tab:amodal_results}
\vspace{-2mm}                                     
\begin{tabular}{lccccc}                           
\toprule
\multirow{2}{*}{\textbf{Model}} & \multicolumn{2}{c}{\textbf{Amodal Mask}} & \multicolumn{3}{c}{\textbf{FG Image Quality}} \\
\cmidrule(lr){2-3}\cmidrule(lr){4-6}
& \textbf{mIoU$\uparrow$} & \textbf{mIoU-inv$\uparrow$} & \textbf{SSIM$\uparrow$} & \textbf{PSNR$\uparrow$} & \textbf{LPIPS$\downarrow$} \\
\midrule
RevealLayer & 0.890 & 0.627 & 0.965 & 24.12 & 0.047 \\
\midrule
Ours (stage 1) & 0.791 & 0.204 & 0.965 & 20.62 & 0.053 \\
\textbf{Ours (stage 2)} & \textbf{0.919} & \textbf{0.734} & \textbf{0.974} & \textbf{26.43} & \textbf{0.031} \\
\bottomrule
\end{tabular}
\vspace{-2mm}
\end{table}

%% file: sections_arxiv/6_conclusion.tex
\section{Conclusion}

We introduce \ourmodel, a diffusion model that jointly decomposes an image into multiple RGBA foreground layers guided by masks and an inpainted background free of objects' cast shadows and reflections, all in a single sampling run. By encoding foreground RGB and alpha separately through the pretrained model's frozen RGB-VAE, \ourmodel is able to generate transparent layers without training a specialized RGBA-VAE or alpha decoder. We also introduce \ourmodel{}-170k, a synthetic dataset of 170k scenes with 396k foreground layers. Trained only on our dataset, \ourmodel achieves state-of-the-art background reconstruction and competitive alpha matting on real-image benchmarks. The same representation and data also support layer fusion,  where \ourmodel takes user-positioned RGBA layers as inputs, harmonizes them with the background, and generates scene effects such as cast shadows and reflections.
We discuss limitations in the Appendix.

\section*{LLM Usage Statement}
We used an internally deployed LLM-based coding assistant to help with coding and experimentation, as well as to assist with writing and editing text. We also use other open-weight generative AI tools and LLMs such as Gemma for caption generation, Z-Image-turbo for image generation, \etc, mentioned in Section~\ref{sec:data_generation} were also used as part of data preparation.

\section*{Acknowledgments}
The authors thank Nithin Gopalakrishnan Nair and Anil Sewani for their valuable feedback and suggestions.

%% file: sections_arxiv/7_appendix.tex
\clearpage
\appendix
\section*{Supplementary Material}

\makeatletter
\let\origaddcontentsline\addcontentsline
\renewcommand{\addcontentsline}[3]{%
  \def\tempext{#1}%
  \def\tocext{toc}%
  \ifx\tempext\tocext
    \origaddcontentsline{atoc}{#2}{#3}%
  \else
    \origaddcontentsline{#1}{#2}{#3}%
  \fi
}
\makeatother


\begingroup
\setcounter{tocdepth}{2}
\hypersetup{
    colorlinks=true,
    linkcolor=black,
    citecolor=blue,
    urlcolor=blue,
    linktoc=all
}
\makeatletter
\@starttoc{atoc}
\makeatother
\endgroup

\section{Layered Data Generation}
\label{app:data_generation}

Few datasets pair composites with high-fidelity clean backgrounds and amodal RGBA layers. MuLAn~\cite{tudosiu2024mulan} decomposes real photographs using off-the-shelf models - its backgrounds can retain object residue or blur, and its foreground layers vary in completeness and edge quality. RevealLayer~\cite{wang2026reveallayer} extracts layers recursively with the mask-free editor Qwen-Image-Edit~\cite{wu2025qwen}. Since such an editor regenerates the full image, small pixel shifts and artifacts are likely to build up over successive passes. Both pipelines begin with actual images, where object detection and segmentation may be missed or mislocalized. We instead build a fully synthetic dataset whose object content is known before rendering (\autoref{fig:data_pipeline}).

\begin{figure*}[h]
    \centering
    \includegraphics[width=\linewidth]{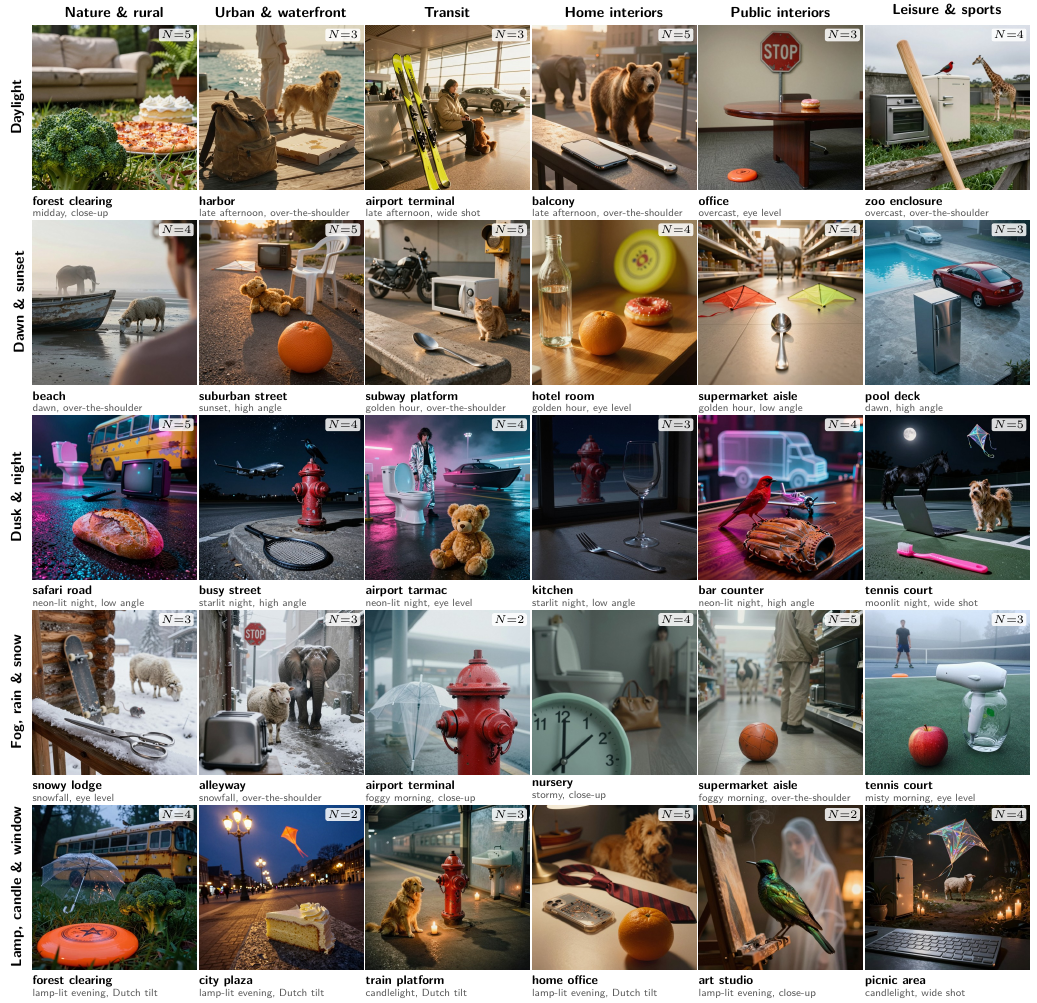}
    \caption{\textbf{Training-set samples.} One composite for each pairing of scene group (columns) and lighting group (rows). The groups are coarse bins of the 77 scene types and 23 lighting conditions in our scene recipes. Labels give the sampled scene type, lighting, and camera angle (one of 7), and $N$ is the number of foreground layers. Objects are sampled from the 80 COCO classes independently of the scene type, so scenes often pair unrelated objects. All images are synthetic.}
    \label{fig:dataset_gallery}
\end{figure*}

\paragraph{Scene composition.} 
Each scene starts by randomly picking a scene type, a lighting condition, a camera angle, and 1--5 objects from the COCO classes, some with translucent attributes. We use Gemma-4-31B~\cite{team2026gemma} as a scene composer. It places the objects into foreground, midground, and background depth bands, scales them consistently with depth, and is instructed to keep only the sampled object without adding others. Gemma 4 then expands the scene layout into a detailed caption with materials and textures, and we use Z-Image-Turbo~\cite{team2025zimage} to generate the image at $1024^2$. The predefined object list guides detection and verification. \autoref{fig:dataset_gallery} shows images from our training set across scene types, lighting conditions, and camera angles. The scene-composition and caption-upsampling prompts are provided in Section~\ref{app:prompts:data}.

\begin{figure*}[h]
    \centering
    \includegraphics[width=\linewidth]{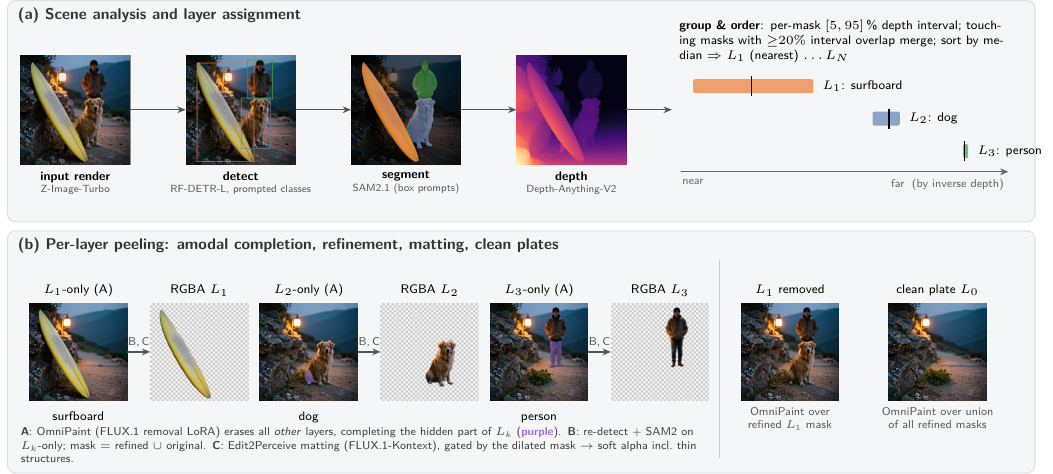}
    \caption{\textbf{De-layering data pipeline.} (a) Prompted detection, segmentation, and depth ordering. (b) Each layer is completed by removing all other objects from the original render with mask-based OmniPaint, then re-segmented and matted; the clean background comes from a single removal over all layers. All images shown are synthetic.}
    \label{fig:delayer_logic}
\end{figure*}

\paragraph{De-layering.} 
We use RF-DETR-L~\cite{robinson2026rf} to detect the sampled object classes and pass the resulting bounding boxes to SAM2.1~\cite{ravi2025sam} to obtain object masks. We additionally employ Depth-Anything-V2~\cite{yang2024depth} to order the objects from near to far, helping us define the layer order. Each layer $L_k$ is then extracted from the original render in three steps as shown in \autoref{fig:delayer_logic}. (i) The mask-based remover OmniPaint~\cite{yu2025omnipaint} erases all other objects at once, completing the parts of $L_k$ they occluded. (ii) We re-detect and re-segment $L_k$ on this isolated image and take the union with the original mask, so recovered regions are included. (iii) Edit2Perceive~\cite{shi2026edit2perceive}, restricted to a dilated version of this mask, predicts a soft alpha matte that preserves hair and thin structures. The background $L_0$ comes from one OmniPaint pass over the union of all refined masks, which also removes the objects' shadows and reflections. Since OmniPaint edits only within the mask and every output is a single edit of the original render, all layers stay pixel-aligned with the composite, avoiding the accumulation of errors from successive removal passes.

\paragraph{Quality control.}
We employ multiple quality-control steps throughout the pipeline. We first check agreement between segmentation masks and alpha mattes to flag inconsistent extractions or fragmented layers. We then use two separate Gemma-4-31B runs, one to assess foreground completeness and the other to assess background plausibility, checking the backgrounds for residual objects and hallucinations during inpainting. The prompts are provided in Section~\ref{app:prompts:qc}. These checks guide the selection of approximately 150k scenes for Stage~1 and 20k scenes with amodal foreground targets. We also manually select 218 held-out scenes containing 509 foreground layers for \ourmodel{}-bench, checking the quality of their foreground and background targets.

\section{Training and Implementation Details}
\label{app:implementation_details}

\subsection{Layer Decomposition}
\label{app:ld:implementation_details}

\paragraph{$F_{\mathrm{in}}$, $F_{\mathrm{out}}$ initialization.} As described in Section~\ref{sec:layer_decomposition} of the main paper, we introduce additional foreground layer projections $F_{\mathrm{in}}$ and $F_{\mathrm{out}}$ by expanding the DiT's pretrained RGB input and output projections to accommodate the additional channels. $F_{\mathrm{in}}$ maps foreground layer tokens to the DiT's hidden dimension. Since the RGB and alpha halves of $z_k$ share the same VAE latent space, we initialize both weight blocks from the pretrained RGB input projection and zero-initialize the mask weights. Similarly, both the RGB and alpha weight blocks of $F_{\mathrm{out}}$ are initialized from the pretrained RGB output projection.

\noindent\textbf{Number of Parameters. }
We train a LoRA rank of 128 comprising 222M LoRA parameters together with 2M parameters in $F_{\mathrm{in}}$ and 1M in $F_{\mathrm{out}}$, totaling approximately 225M trainable parameters.

\begin{figure*}[t]
    \centering
    \includegraphics[width=\textwidth]{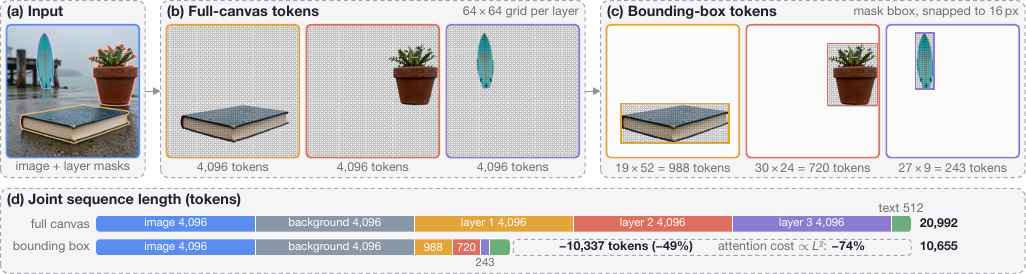}
    \caption{\textbf{Foreground layer tokenization} on a sample three-layer scene from \ourmodel-bench.
    (a) Input image with the mask outline of each object layer.
    (b) Full-canvas tokenization allocates tokens over the entire canvas for each foreground layer.
    (c) Bounding-box tokenization retains only the tokens within each layer's box, preserving their positions on the full canvas.
    (d) The total sequence length reduces from 20,992 to 10,655 tokens (by $49\%$), and the approximate attention cost ($\propto L^2$) by 74\%.}
    \label{fig:bbox_tokens}
\end{figure*}

\paragraph{Foreground tokenization.} As described in Section~\ref{sec:layer_decomposition}, we follow~\cite{wang2026reveallayer, pu2025art} and tokenize each foreground layer within an enclosing bounding box. During training, we expand the box using padding sampled uniformly between 0\% and 20\% of the corresponding box dimension on each side, then crop both layer $L_k$ and mask $M_k$ to this box. This exposes the model to both tight and loose boxes.
The spatial RoPE coordinates $(h,w)$ retain each crop's position on the full canvas, preserving spatial alignment with the input image. Foreground token counts therefore scale with bounding-box area, while the input image and background remain tokenized over the full canvas.

\autoref{fig:bbox_tokens} shows the reduction in tokens for a sample three-layer scene. Full-canvas tokenization allocates 4,096 tokens to every foreground layer, including its transparent surroundings. Tokenizing only the foreground crops reduces the joint sequence length from a total of 20,992 to 10,655 tokens in this example. \autoref{tab:bbox_tokens} reports the savings across \ourmodel{}-bench. Averaged over scenes, cropping reduces foreground tokens by 82\% and the joint sequence length by 40\%, with the latter reduction reaching 63\% for five foreground layers. The estimated quadratic attention cost, proportional to the squared sequence length, decreases by approximately 62\%.

\input{tables/appendix/bbox_tokens}

On a single H100 (80 GB, batch size 1), the cropped tokenization speeds up training steps by $1.5\times$, $2.0\times$, and $2.6\times$ for one, two, and three foreground layers, respectively, while reducing peak GPU memory by 18--42\%. Full-canvas tokenization exceeds GPU memory for four- and five-layer examples. For three-layer inference, cropping reduces latency from 84.3 to 33.2\,s, a $2.5\times$ speedup.

\noindent\textbf{Layer positional encodings.} To distinguish the layers apart, we use the temporal axis of FLUX.2's four-dimensional RoPE where the composite input image has $T{=}{-}10$, the background image to be generated has $T{=}0$, and each foreground layer $k$ has $T{=}10k$. 

\paragraph{Mask conditioning.}
The binary mask $M_k$ specifies the foreground object to extract and serves as spatial conditioning throughout denoising. As described in Section~\ref{sec:layer_decomposition}, we use pixel unshuffling to rearrange its pixel values into channels at the spatial resolution of the foreground latent similar to ~\cite{flux1tools2024}. This lossless rearrangement preserves the mask values without introducing VAE compression. The resulting features are concatenated with the noisy foreground latent along the channel dimension. The conditioning mask differs from the target alpha matte: the mask identifies the requested object, whereas the alpha matte represents its continuous opacity and is generated jointly with RGB in the VAE latent space.

\paragraph{Mask augmentations.}
Users rarely draw pixel-accurate masks, so we perturb each foreground layer's conditioning mask independently during both training stages while its RGBA target stays unchanged. We coarsen and dilate 50\% of masks by expanding their boundaries outward by approximately 10 pixels. We coarsen and erode another 30\% of the input masks by shrinking their boundaries inward by approximately 10 pixels. The remaining 20\% of masks are unchanged. These augmentations expose the model to conditioning masks that extend beyond the object or omit parts of it.

\paragraph{Alpha loss.} Flow matching on the alpha latent alone produces soft and blurry mattes as shown in Section~\ref{app:ablations}. We therefore use a standard pixel-space image matting loss~\cite{yao2024vitmatte}, adapted from Edit2Perceive~\cite{shi2026edit2perceive} to supervise object boundaries and semi-transparent regions. For each foreground layer, we estimate the clean alpha latent as $\hat{z}^{\alpha}_{k,0}=z^{\alpha}_{k,t}-t\hat{v}^{\alpha}_k$ and decode it with the frozen VAE to obtain $\hat{\alpha}_k$. 
Since no trimaps are available during training, we derive the unknown region $B_k=\{\mathrm{dilate}_r(\alpha_k)>0.02\}\cap\{\mathrm{erode}_r(\alpha_k)<0.98\}$ from the ground-truth alpha matte. This region covers object boundaries and semi-transparent areas. The alpha loss, adapted from ~\cite{shi2026edit2perceive} combines absolute, squared, and gradient errors:

\begin{equation}
\begin{aligned}
\mathcal{L}_{\alpha}^{k}
= \frac{1}{|B_k|}\sum_{p\in B_k}\Big[
&|\hat{\alpha}_k-\alpha_k|
+(\hat{\alpha}_k-\alpha_k)^2 \\
&+\big(
\|\nabla_{\sigma}\hat{\alpha}_k\|
-\|\nabla_{\sigma}\alpha_k\|
\big)^2
\Big](p),
\end{aligned}
\label{eq:band_loss}
\end{equation}

where $p$ indexes pixels in $B_k$ and $\nabla_{\sigma}$ denotes Gaussian-derivative filtering with $\sigma=1.4$. Each term is normalized by the number of supervised pixels $|B_k|$. We use $r=10$ pixels at the training resolution and linearly increase $\lambda_{\alpha}$ from zero to 0.25 over the first 200 iterations of Stage~1.

\begin{figure}[t]
    \centering
    \includegraphics[width=\linewidth]{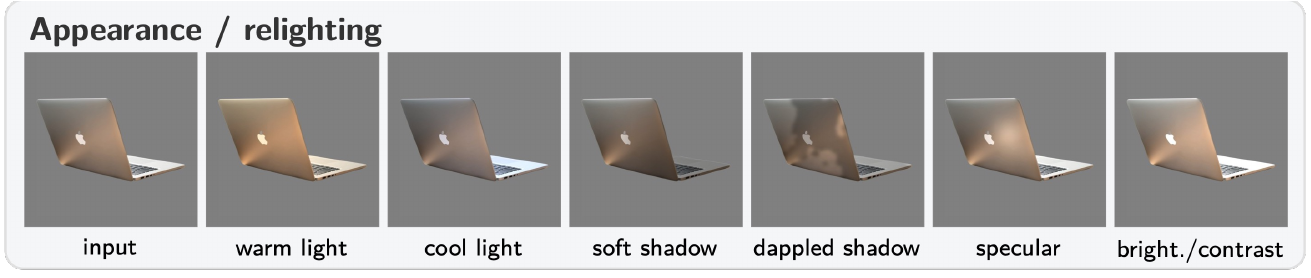}
    \caption{\textbf{Foreground appearance augmentations for layer fusion.} Examples of lighting changes, synthetic shadows and highlights, and brightness and contrast adjustments applied to foreground inputs during training. The background and target composite remain unchanged.}
    \label{fig:fusion_aug}
\end{figure}

\input{tables/appendix/vae_roundtrip}

\begin{figure*}[t]
    \centering
    \setlength{\tabcolsep}{1pt}
    \begin{tabular}{cccccc}
        \includegraphics[width=0.155\textwidth]{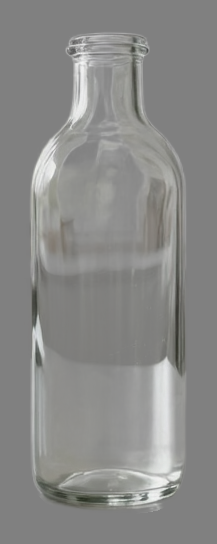} &
        \includegraphics[width=0.155\textwidth]{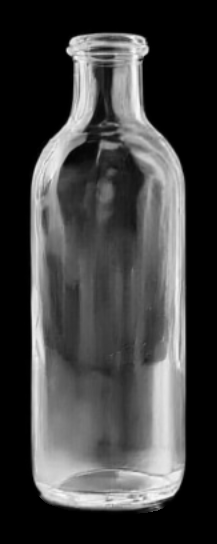} &
        \includegraphics[width=0.155\textwidth]{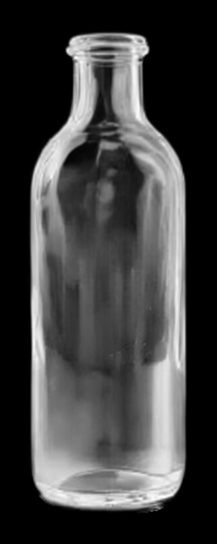} &
        \includegraphics[width=0.155\textwidth]{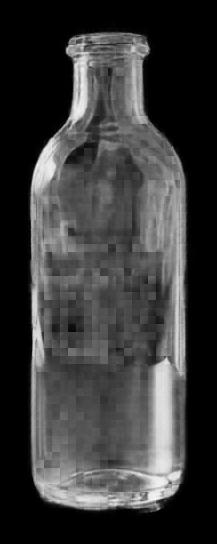} &
        \includegraphics[width=0.155\textwidth]{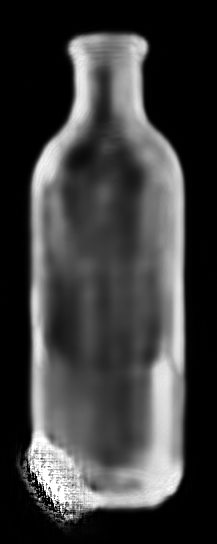} &
        \includegraphics[width=0.155\textwidth]{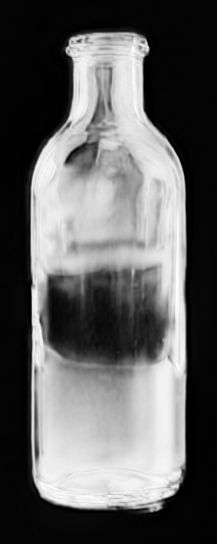} \\
        \small GT layer & \small GT $\alpha$ & \small \textbf{Ours} & \small RevealLayer & \small LayerDiffuse & \small LayerDiffuse \\
        & & \scriptsize FLUX.2 [klein] & \scriptsize FLUX.1 [dev] & \scriptsize FLUX.2 [klein] & \scriptsize FLUX.1 [dev], public \\
    \end{tabular}
    \caption{\textbf{RGBA round-trip reconstruction.} For a transparent glass bottle, \ourmodel's RGBA encoding with frozen-VAE preserves the soft matte. RevealLayer produces patch/pixelated artifacts, while LayerDiffuse blurs details or misestimates the opacity.}
    \label{fig:vae_roundtrip}
\end{figure*}

\subsection{Layer Fusion}
\label{app:lf:implementation_details}
For layer fusion, we train a separate LoRA adapter of rank 128 in the same attention and MLP modules used for decomposition, together with the foreground input projection $F_{\mathrm{in}}$. Training uses a single stage with the RGB VAE frozen. The foreground RGBA layers and background RGB image serve as conditioning inputs, and the original RGB composite is the target, supervised by the flow-matching objective described in Section~\ref{sec:layer_fusion}. The optimizer, learning-rate schedule, iteration count, global batch size, resolution, and hardware match Stage~1 decomposition, as described in the main paper. The goal here is to demonstrate that \ourmodel's RGBA representation used for decomposition also supports the complementary task of layer fusion, where the model can accept RGBA layers as input.

Since each foreground layer is extracted from the target image, we augment the foreground layers to encourage better fusion with the background while the background and target composite remain unchanged. Inspired by illumination augmentation~\cite{zhang2025scaling}, we apply lighting changes, such as synthetic shadows and highlights, and brightness and contrast adjustments (\autoref{fig:fusion_aug}).

\input{tables/appendix/ablation_training_stages_v2}
\input{tables/appendix/ablation_loss_v2}

\section{Additional Ablations}
\label{app:ablations}

\subsection{RGBA Representation: VAE Round Trip}
\label{app:vae_roundtrip}

We evaluate the RGBA representation introduced in Section~\ref{sec:rgba_representation} of the main paper by measuring how accurately encoding and decoding reconstruct ground-truth layers. We use all 509 foreground layers of \ourmodel{}-bench at full $1024^2$ resolution, with each method's own pre- and post-processing mode in bf16. \ourmodel's representations separately encode the RGB image and three-channel-replicated alpha matte using the frozen FLUX.2 [klein] VAE (Equations~\ref{eq:rgba_encoding} and~\ref{eq:rgba_decoding} in the main paper).

We compare against three alternatives:
(i) RevealLayer's RGBA-VAE (or XVAE)~\cite{wang2026reveallayer}, which uses a frozen FLUX.1~[dev] RGB encoder and generates RGBA layers using a transparency decoder adapted from ART~\cite{pu2025art}.
(ii) LayerDiffuse~\cite{zhang2024transparent} adapted to the FLUX.2 [klein] VAE and trained on \ourmodel{}-170k for 11k iterations.
(iii) The publicly available FLUX.1 [dev] implementation of LayerDiffuse.
To compare methods using the same base VAE, we also apply \ourmodel's separate RGB and alpha encoding and decoding to the frozen FLUX.1~[dev] VAE, the same base VAE used by RevealLayer and LayerDiffuse. In addition to the full benchmark, we report results on 102 layers with substantial transparency, defined as having at least 30\% of foreground pixels with $0.02<\alpha<0.98$.

\autoref{tab:vae_roundtrip} shows that separately encoding RGB and alpha through a frozen RGB VAE improves matte reconstruction over the evaluated RGBA alternatives. With FLUX.2 [klein] VAE as backbone, \ourmodel's RGBA representation reduces alpha SAD from 2.67 to 0.83 and improves alpha PSNR by 13\,dB compared with LayerDiffuse's RGBA-VAE when adapted to the same VAE backbone. It also achieves lower alpha MSE, gradient error, and connectivity error than RevealLayer and the original LayerDiffuse RGBA-VAEs, respectively. The advantage is particularly apparent on soft mattes, where alpha SAD decreases from 8.47 to 1.12. \autoref{fig:vae_roundtrip} shows that \ourmodel better preserves spatial variations in the glass bottle's alpha matte, while RevealLayer introduces pixelated artifacts and LayerDiffuse blurs details or misestimates opacity. 

This RGBA round-trip evaluation measures how well the VAEs preserve foreground appearance and transparency, both important for accurate image-to-layer generation. Applying \ourmodel's RGBA encoding method to FLUX.1~[dev] achieves lower alpha reconstruction errors than FLUX.2~[klein], showing its effectiveness across both pretrained VAEs. With FLUX.2~[klein], we observe small residual alpha values of approximately $1/255$ in fully transparent regions. These errors accumulate over the full canvas and increase SAD, particularly for small objects. During decomposition, we decode only each foreground crop and keep pixels outside its bounding box fully transparent. The round-trip results demonstrate that \ourmodel's RGBA encoding supports accurate RGBA reconstruction without additional VAE or transparency-decoder training.

\subsection{Progressive Training}
\label{app:abl:progresstive_training}
We additionally evaluate Stage~2 refinement on background inpainting and foreground matting, complementing the amodal completion results presented in Section~\ref{sec:ablations} and \autoref{tab:amodal_results}. Stage~1 trains the LoRA adapters together with $F_{\mathrm{in}}$ and $F_{\mathrm{out}}$ for 18,000 iterations on approximately 150k layered scenes. Stage~2 starts from this checkpoint, freezes both projections, and fine-tunes only the LoRA adapters for 300 iterations at a learning rate of $1{\times}10^{-5}$ on approximately 20k scenes with complete amodal foreground targets.

~\autoref{tab:stage_ablation} compares the Stage~1 checkpoint with the final Stage~2 model. Refinement reduces all five matting errors on AIM-500, with SAD decreasing from 32.0 to 28.7. Background inpainting also improves modestly across all reported metrics on OBER-Test and OmniPaint-Bench. Together with the amodal completion results in the main paper, these findings show that the short refinement stage, accounting for about 2\% of the total training iterations, improves object completeness and alpha accuracy while preserving background reconstruction quality.

\input{tables/appendix/ablation_alpha_weight}
\input{tables/appendix/ablation_token_layout}

\subsection{Alpha Loss Supervision}
\label{app:loss_stage_ablation}

We extend the qualitative comparison in \autoref{fig:abl_training_loss}(b) of the main paper with a quantitative evaluation of the alpha loss defined in Equation~\ref{eq:band_loss}. We train two models, with and without alpha loss supervision, keeping the training data, two-stage schedule, and all other hyperparameters fixed.
As shown in \autoref{tab:loss_ablation}, alpha loss supervision improves all five matting metrics on AIM-500, with SAD decreasing from 32.7 to 28.7. By supervising the decoded matte within the unknown band $B_k$, the loss directly targets boundaries and semi-transparent regions, consistent with the improved preservation of cage wires and volleyball net structures shown in \autoref{fig:abl_training_loss}(b) in the main paper. Background inpainting remains comparable on OBER-Test and OmniPaint-Bench, indicating that the additional alpha supervision improves foreground extraction without compromising background reconstruction.

\subsection{Alpha Loss Weight}
\label{app:alpha_weight}

We study the effect of the alpha-loss weight $\lambda_{\alpha}$ in Eq.~3 on foreground matting and background inpainting. We train \ourmodel with $\lambda_{\alpha}\in\{0, 0.12, 0.20, 0.25, 0.36\}$, using the same setting in both stages while keeping the training data, two-stage schedule, random seed, and all other hyperparameters fixed. $\lambda_{\alpha}=0$ and $\lambda_{\alpha}=0.25$ correspond to the flow-matching-only baseline and our final model, respectively, as evaluated in \autoref{tab:loss_ablation}.

As shown in \autoref{tab:alpha_weight_ablation}, alpha supervision improves on all five matting metrics on AIM-500 compared with flow matching alone. Weights between 0.12 and 0.25 reduce SAD from 32.7 to 28.7--29.6, while $\lambda_{\alpha}=0.36$ further reduces it to 24.5 and achieves the lowest MSE, MAD, and connectivity error. Background inpainting remains largely stable on OmniPaint-Bench. On OBER-Test, however, increasing the weight from 0.25 to 0.36 raises FID from 18.49 to 20.54 and also increases LPIPS, while PSNR and SSIM remain similar. We therefore use $\lambda_{\alpha}=0.25$ for joint foreground and background generation, as it balances matting and inpainting quality in both quantitative and qualitative comparisons, as both are important for layer decomposition.

\subsection{Channel vs. Sequence Concatenation of \\ RGBA Latents}
\label{app:token_layout}
As described in Section~\ref{sec:rgba_representation}, we concatenate each foreground layer's RGB and alpha latents along the channel dimension, so each layer keeps the token count of an RGB image. Here, we compare this design choice with the common alternative of sequence concatenation, which represents RGB and alpha as separate token groups, doubling the foreground token count.

\paragraph{Setup.} For sequence concatenation, the RGB and alpha latents of layer $k$ are each concatenated with the same pixel-unshuffled mask features and embedded by separate input projections. Both projections are initialized from the pretrained RGB projection, with zero-initialized mask weights, as for $F_{\mathrm{in}}$. RGB and alpha tokens share spatial and layer positions but use distinct values on the fourth RoPE axis and separate learned role embeddings. Each token now predicts a $d$-channel velocity, so both groups reuse the frozen pretrained output projection in place of $F_{\mathrm{out}}$. All other settings match \ourmodel: training data, both training stages (18,000 and 300 iterations), hyperparameters, and random seed, with approximately 225M trainable parameters each.

\paragraph{Results.} 
We show in \autoref{tab:token_layout_ablation} that both sequence and channel concatenation achieve comparable quality on background inpainting and foreground extraction, with neither layout consistently outperforming the other. With similar scores, channel concatenation reduces the average training time from 5.04 to 3.68 seconds per iteration when measured on the same hardware using eight H100 GPUs. We also see an inference speedup where \ourmodel's channel concat reduces average inference time from 51.2 to 37.5 seconds per image on a single H100 GPU. The largest inference overhead occurs on AIM-500, where the foreground object covers most of the image. These results support channel concatenation as a more efficient choice while maintaining comparable reconstruction and matting quality.

\section{Additional Results}

For both layer decomposition and fusion, our comparisons are limited to baselines with publicly available model checkpoints for image-to-layer tasks.

\subsection{Multi-layer decomposition on RevealLayerBench}
\label{app:reveallayer-multilayer}

We complement the background inpainting results in \autoref{tab:bg_inpainting} with an evaluation of overall layer quality and foreground generation on RevealLayerBench~\cite{wang2026reveallayer}.

\paragraph{Overall layer quality.}
We evaluate \ourmodel on multi-object decomposition on the RevealLayerBench. Following CLD~\cite{liu2025controllable} and RevealLayer~\cite{wang2026reveallayer}, we use Q-Insight~\cite{li2026q} to assess semantic consistency, visual fidelity, and editability of the predicted layers. These metrics assess whether the decomposition produces semantically complete objects, preserves their appearance, and also provides useful layers for subsequent editing. As shown in \autoref{tab:multi_layer}, \ourmodel achieves scores of 4.10, 3.94, and 4.14, respectively, compared with RevealLayer's 4.09, 3.91, and 4.14. \ourmodel achieves Q-Insight scores comparable to RevealLayer across all three criteria on scenes with multiple foreground objects. Prompts used are reported in Section~\ref{app:prompts:eval}

\input{tables/appendix/multi-layer_qinsight}
\input{tables/appendix/reveallayer-bench-results}

\paragraph{Foreground generation.}
We evaluate all 548 foreground layers in RevealLayerBench following the authors' released evaluation protocol. Each RGBA layer is composited over white on the full $1024^2$ canvas. We report PSNR, LPIPS, FID, SSIM, and MSE on the composites, and SoftIoU, MSE, and MAD on the alpha mattes for transparency.
We evaluate RevealLayer using its released inference code
and default settings.

\autoref{tab:rlb_fg} shows that \ourmodel achieves lower pixel-level alpha errors, slightly higher SSIM, and lower composite MSE, while matching RevealLayer's LPIPS at the reported precision. These results complement its slightly higher Q-Insight consistency and fidelity scores and matching editability score. RevealLayer achieves higher PSNR and SoftIoU and lower FID, so the relative performance varies across metrics. Together with the background results in \autoref{tab:bg_inpainting}, these evaluations show that \ourmodel achieves stronger background inpainting and competitive multi-layer foreground generation with lower pixel-level alpha errors, while using the original frozen RGB VAE without training a dedicated RGBA-VAE or a separate transparency decoder.

\begin{figure}[t]
    \centering
    \includegraphics[width=\linewidth]{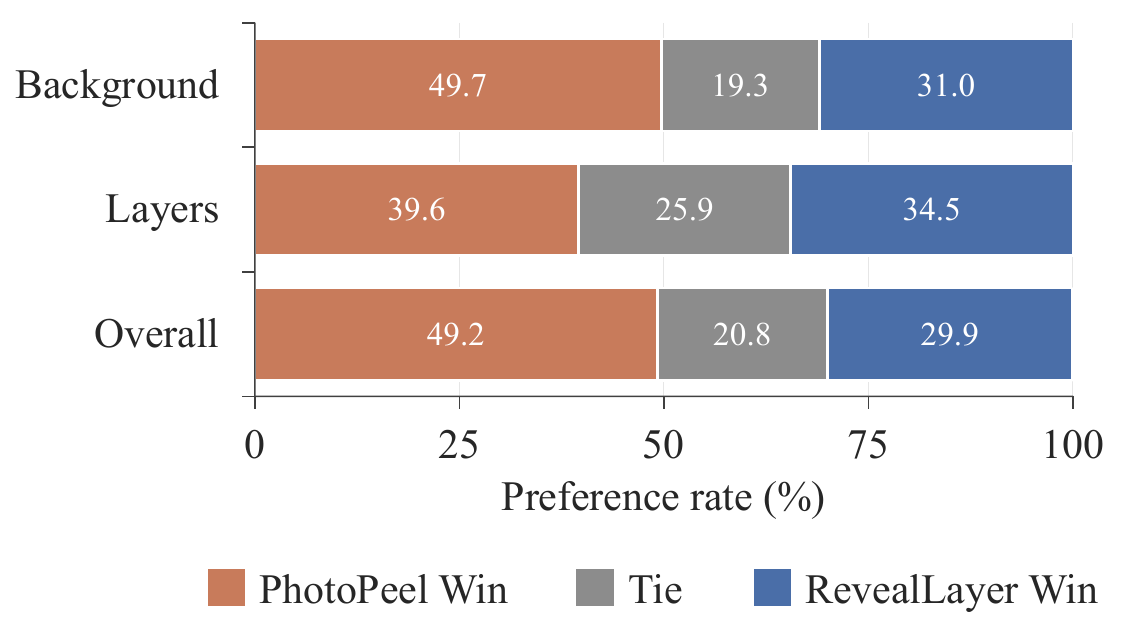}
    \caption{\textbf{User study.} \ourmodel and RevealLayer comparison on the RevealLayerBench-Wild.}
    \label{fig:user_study_results}
\end{figure}

\begin{figure}[t]
    \centering
    \includegraphics[width=0.82\linewidth]{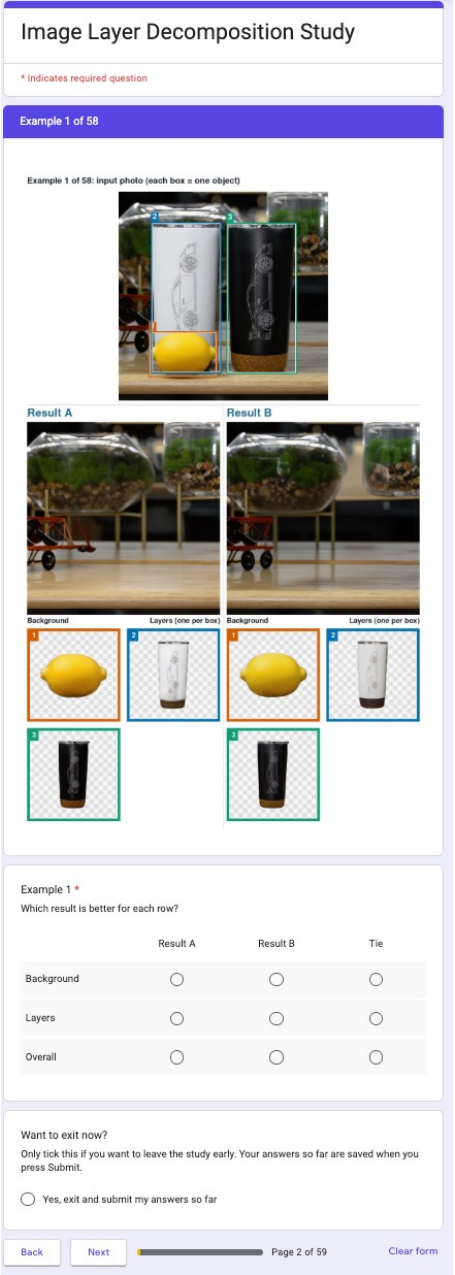}
    \caption{Each example presents the input image with selected objects marked and two models' decomposition outputs labeled A and B. Participants select A, B, or a tie for background, foreground-layer, and overall decomposition quality. The assignment of methods to A and B is randomized.}
    \label{fig:user_study_interface}
\end{figure}

\subsection{User Study}
\label{app:user_study}

To complement the reference-based evaluation, we conduct a small pairwise user study on RevealLayer's wild benchmark~\cite{wang2026reveallayer} between \ourmodel and RevealLayer, which does not provide ground-truth foreground or background layers. We select 58 of its 73 images that have at most five foreground layers, matching the layer-count range used during training.

\paragraph{Study protocol.}
The study involves six participants. Before participation, we explain the study's purpose, expected duration of 20--30 minutes, and the data collected: a self-chosen username and per-question preferences. Participation is voluntary, and participants can end the questionnaire at any time and submit their completed responses. We do not collect any personal information. We report the aggregated preference results.

For each scene, the form displays the input image with the selected objects marked, followed by the generated backgrounds and foreground layers from \ourmodel and RevealLayer, labeled Result A and Result B (\autoref{fig:user_study_interface}). The assignment of methods to A and B is randomized with equal probability. Participants independently choose A, B, or a tie for background quality, foreground-layer quality, and overall decomposition quality. Foreground layers are assessed together for each scene. For each criterion, we report the percentage of completed responses preferring \ourmodel, RevealLayer, or a tie.

\paragraph{Results.}
\autoref{fig:user_study_results} shows that \ourmodel receives more preferences than RevealLayer across all three criteria. Participants show a stronger preference for \ourmodel's backgrounds, while foreground-layer preferences are closer, with a smaller advantage for \ourmodel (39.6\% versus 34.5\%). These preferences are consistent with the quantitative and qualitative results reported in Sections~\ref{sec:results} and~\ref{app:reveallayer-multilayer}. Users preferred \ourmodel for overall layered decomposition quality in 49.2\% of responses compared to RevealLayer in 29.9\%, with 20.8\% ties.

\subsection{Inference Efficiency}

We measure inference latency and peak GPU memory on a single H100 (80\,GB, bf16, batch size 1) at $1024\times1024$, excluding model loading and disk I/O. Each method uses its default sampling settings of 28 steps for \ourmodel and 30 for RevealLayer~\cite{wang2026reveallayer}. We evaluate across ten scenes with three foreground layers each, with three runs per scene. \ourmodel takes 33.2\,s on average compared with 67.2\,s for RevealLayer, approximately half the inference time, while reducing peak allocated GPU memory from 43.9 to 35.3\,GiB.

Both \ourmodel and RevealLayer tokenize foreground layers within their bounding boxes, processing the same average number of tokens per DiT pass (10,505), with similar compute per step (419 versus 432 TFLOP). Thus, the measured speedup does not come from a shorter token sequence, but reflects differences in the inference pipelines under these settings. \autoref{tab:latency_reveallayer} extends this comparison to one to five foreground layers, averaging results over three scenes per layer count. \ourmodel maintains roughly half the latency across the layer counts, while its peak memory remains near 35\,GiB. RevealLayer's peak memory increases from 39.2 to 48.7\,GiB, widening the memory gap as more layers are generated.

\input{tables/appendix/inference_latency}
\input{tables/appendix/fusion-omnipaint}

\subsection{Additional Layer Fusion Results}

We present additional layer fusion results on OmniPaint-Bench (with perturbed foreground appearance)~\cite{yu2025omnipaint}, DESOBAv2~\cite{liu2024shadow}, and two iHarmony4 subsets~\cite{DoveNet2020, cong2019image}. For DESOBAv2 and iHarmony4, we use OmniPaint to remove the masked foreground regions and construct the background inputs, and use the dataset masks to extract the foreground layers. We follow the same evaluation protocol as defined in Section~\ref{subsec:exp_setup}. Our goal is to demonstrate that \ourmodel's RGBA representation also supports the complementary task of layer fusion, where RGBA layers can serve as inputs.

\paragraph{OmniPaint-Bench.}
\autoref{tab:omnipaint_single_layer_fusion} in the main paper reports layer fusion results on OmniPaint-Bench using unmodified foreground layers. Here, we perturb the input foregrounds through changes in brightness, contrast, saturation, and color cast following the HFlickr subset of iHarmony4~\cite{DoveNet2020, cong2019image}. This tests fusion when the supplied foreground appearance differs from the target scene. \autoref{tab:fusion_omnipaintaug} shows that \ourmodel achieves the best results across all eight metrics among the compared methods. Compared with MagicQuill V2, DINOv2 similarity increases from 0.9138 to 0.9751 and LPIPS decreases from 0.1526 to 0.1127. Object identity metrics compare the generated foreground with the corresponding region of the real reference image. These results show stronger agreement with the reference foreground and composite despite the input appearance perturbations.

\paragraph{DESOBAv2.}
We next evaluate layer fusion on 750 test set images from DESOBAv2~\cite{liu2024shadow}, a dataset for shadow generation in natural scenes. As shown in \autoref{tab:fusion_desobav2}, \ourmodel leads across all eight metrics, improving both object similarity and full-image generation. Compared with MagicQuill V2, it increases DINOv2 similarity from 0.9581 to 0.9840 and PSNR from 22.09 to 25.85. These results extend the fusion evaluation to natural scenes with object--shadow interactions.

\paragraph{iHarmony4.}
We evaluate foreground harmonization on the HFlickr and Hday2night test subsets of iHarmony4~\cite{DoveNet2020, cong2019image}, containing 828 and 133 images, respectively. \autoref{tab:fusion_iharmony4} shows that \ourmodel is the best or second best on every metric in both subsets, achieving the highest DINOv2 and CUTE similarities and the lowest FID. These results demonstrate that \ourmodel's RGBA representation used for decomposition also supports the complementary task of layer fusion, allowing foreground layers to serve as model inputs. This provides a basis for future work on improving layer fusion and harmonization quality using the same representation

\input{tables/appendix/fusion_results}

\subsection{Additional Qualitative Results}

\begin{figure*}[h]
    \centering
    \includegraphics[width=\linewidth]{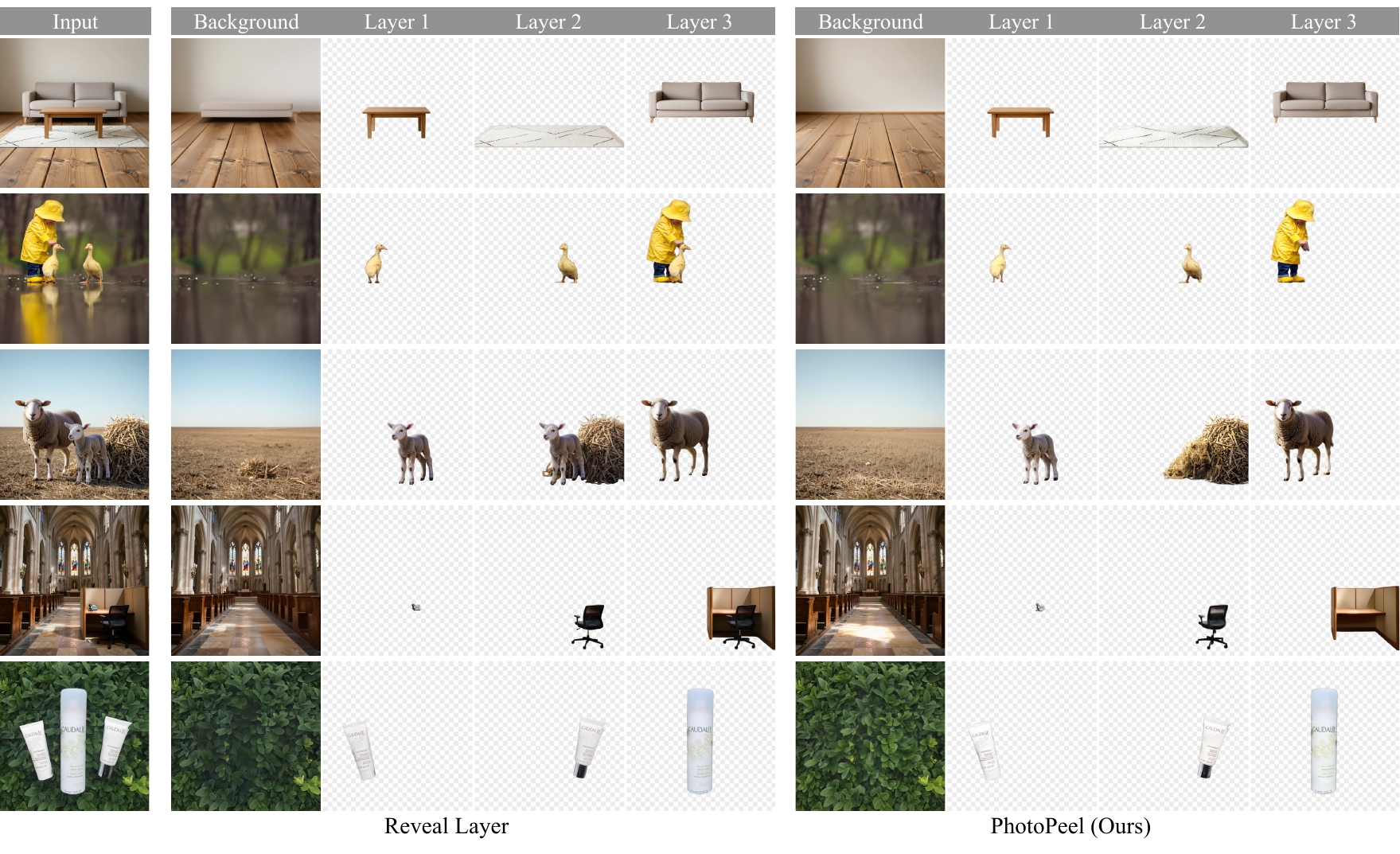}
    \caption{Additional Results on RevealLayerBench}
    \label{fig:app:reveal-layer-bench}
\end{figure*}

\begin{figure*}[h]
    \centering
    \includegraphics[width=\linewidth]{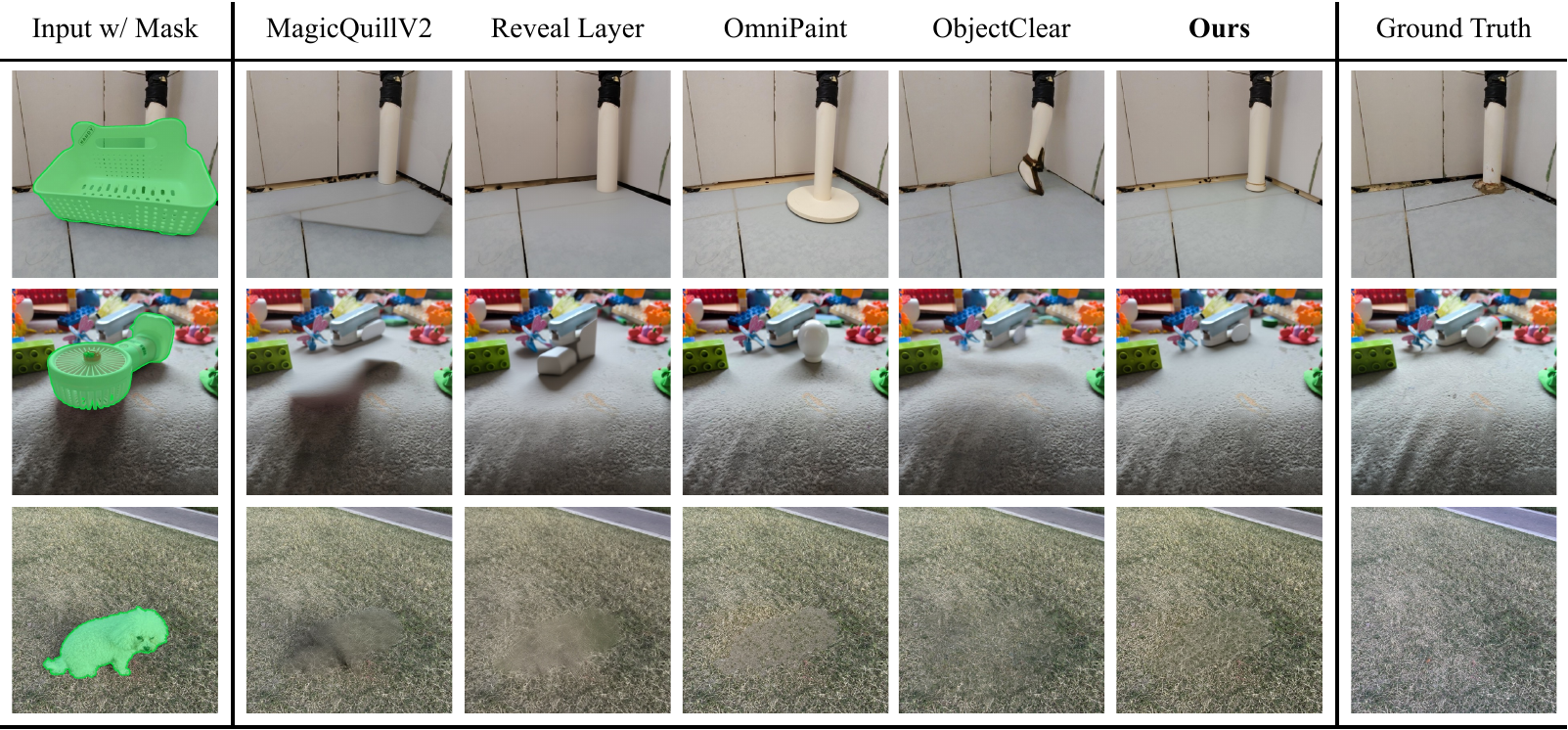}
    \caption{Additional Results on OmniPaint-Bench}
    \label{fig:app:OmniPaintBench}
\end{figure*}

\begin{figure*}[h]
    \centering
    \includegraphics[width=\linewidth]{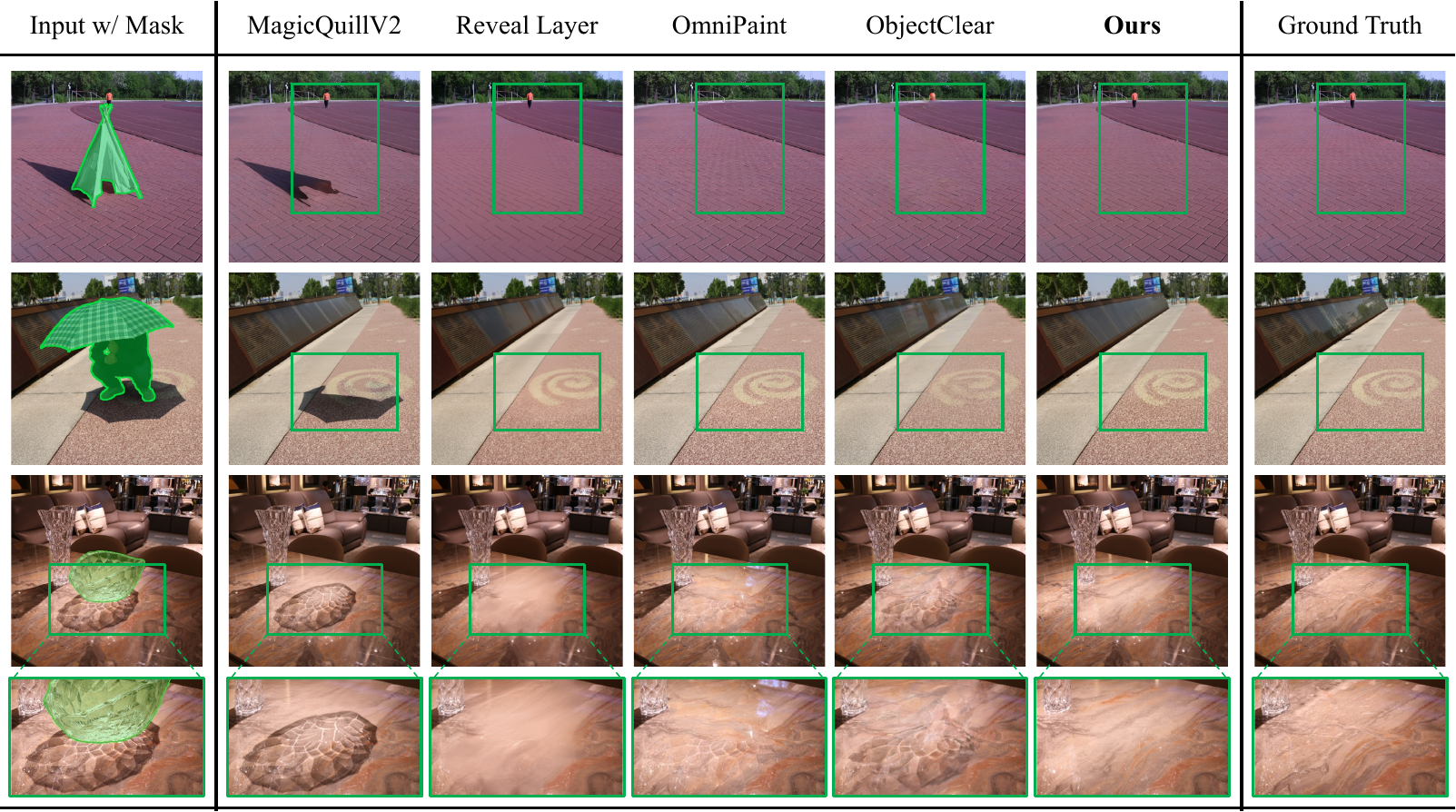}
    \caption{Additional Results on OBER-Test}
    \label{fig:app:Ober-test}
\end{figure*}

\begin{figure*}[h]
    \centering
    \includegraphics[width=\linewidth]{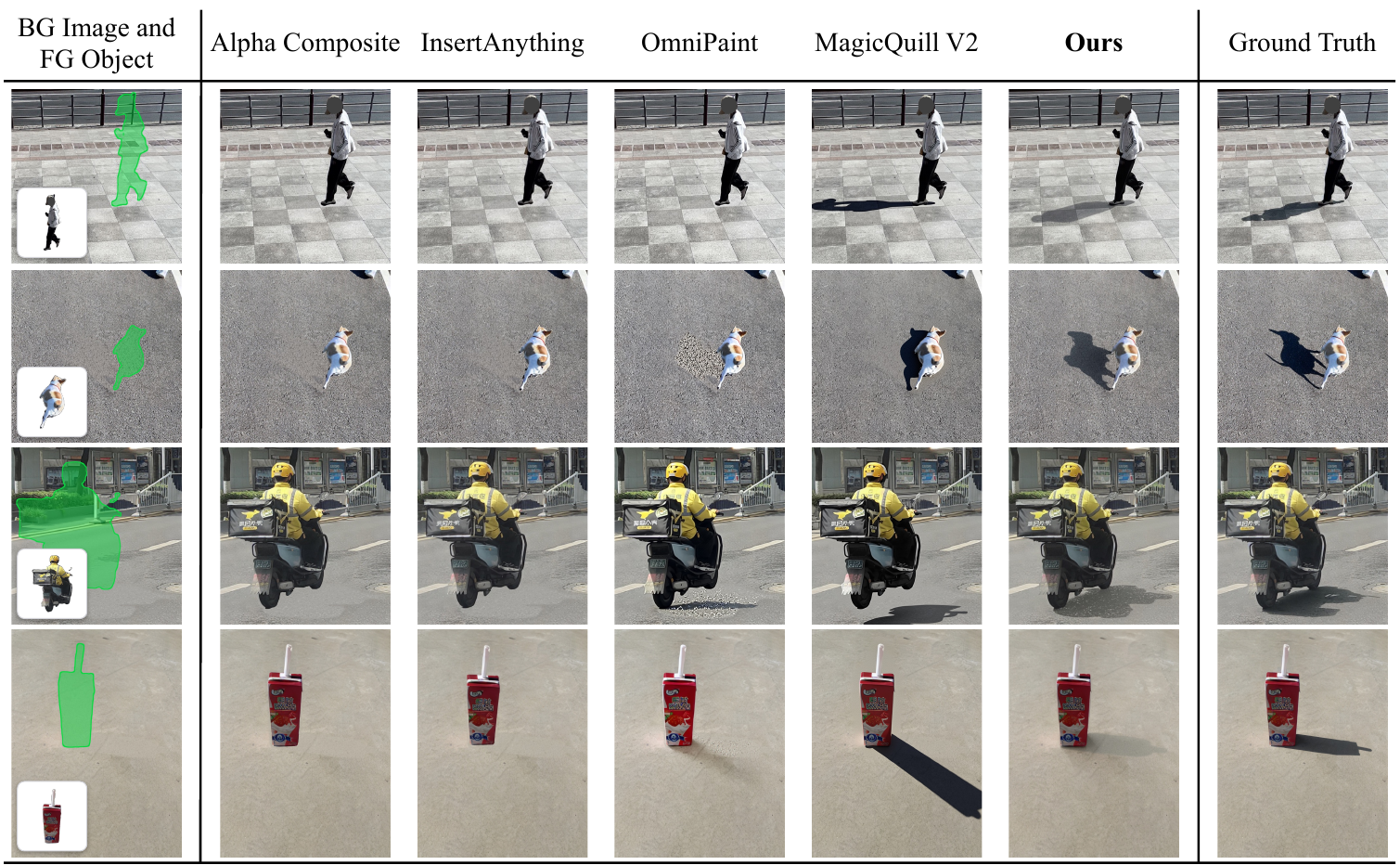}
    \caption{Additional Results on DESOBAv2}
    \label{fig:app:fusion-desoba}
\end{figure*}

\begin{figure*}[h]
    \centering
    \includegraphics[width=\linewidth]{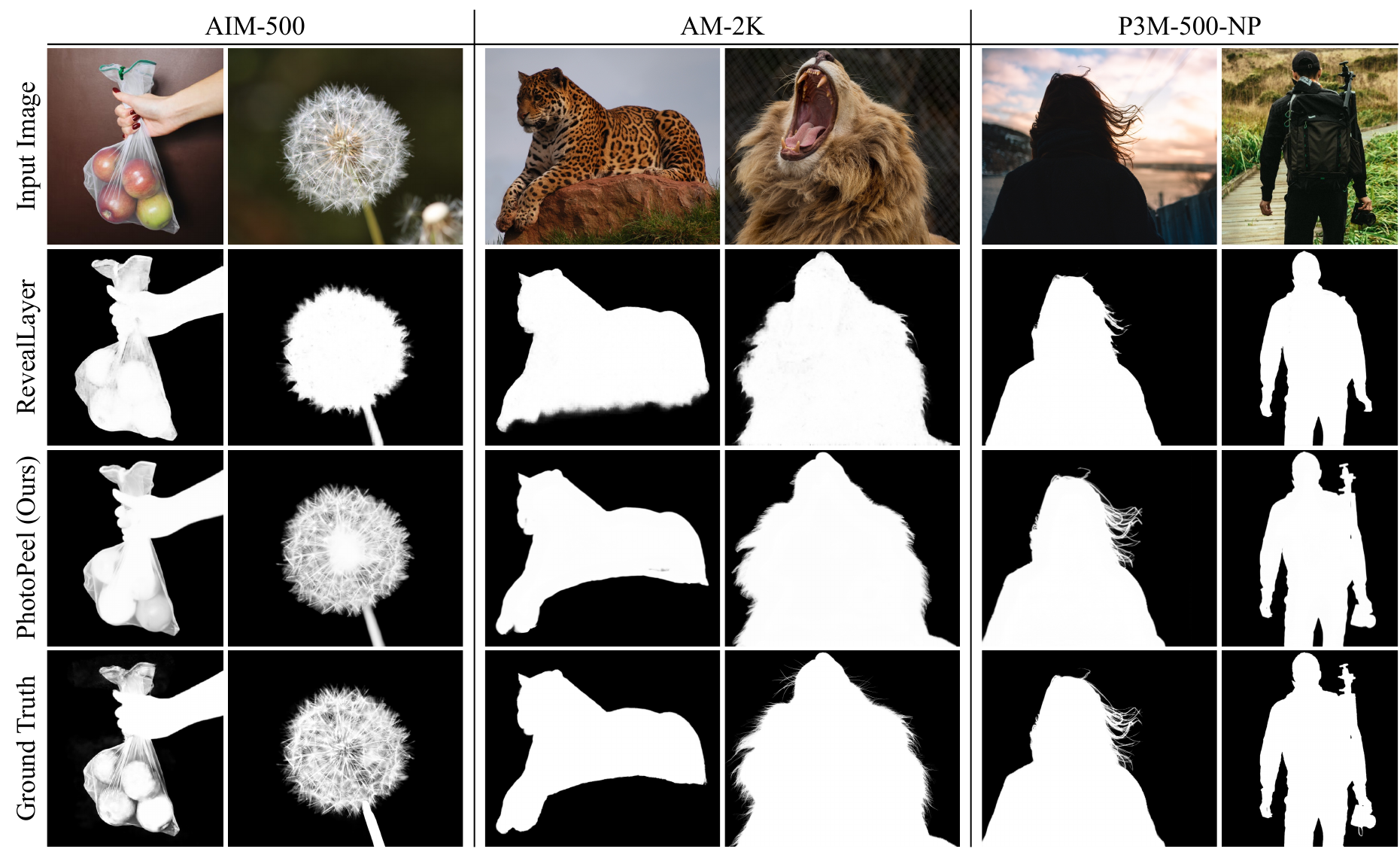}
    \caption{Additional Results on AM-2k, P3M-500-NP and AIM-500}
    \label{fig:app:matting}
\end{figure*}

\autoref{fig:app:reveal-layer-bench}, \ref{fig:app:OmniPaintBench}, \ref{fig:app:Ober-test} \ref{fig:app:fusion-desoba} and \ref{fig:app:matting} provide additional qualitative results.

\section{Limitations and Future Work}
\label{app:limitations}

\ourmodel is only trained and evaluated with up to five foreground layers per scene and requires additional training on more complex scenes to adapt to more layers. Completing heavily occluded objects also remains challenging, particularly when little of the object is visible to guide the generation of its hidden structure. Extending training coverage to more layers and severe occlusions is a direction for future work.

For layer fusion, foreground harmonization remains challenging when the supplied foreground layers differ substantially in appearance from the destination scene. Our fusion model is trained on inverted layered data with little foreground augmentation, without training on dedicated harmonization datasets. Incorporating such data may improve object harmonization. Additionally, depth-dependent effects are challenging; for instance, adding a new layer in portrait images requires adjusting the sharpness of the foreground and blurring or sharpening further objects when transitioning between different scenes.

Currently, layer decomposition and layer fusion use separate LoRA adapters. Future work could explore a unified model that supports both tasks in a single model while retaining the frozen RGB VAE and RGBA representation.

\input{sections_arxiv/8_prompts}

%% file: tables/appendix/bbox_tokens.tex
\begin{table}[t]
    \centering
    \caption{
    \textbf{Token reduction from foreground cropping on \ourmodel{}-bench.} $N$ denotes the number of foreground layers. The total sequence length $L$ includes the input image and background (4,096 tokens each), text (512 tokens), and foreground layers. Full-canvas tokenization uses 4,096 tokens per foreground layer. Reductions are computed relative to full-canvas tokenization and averaged over scenes. The $L^2$ column estimates the reduction in the quadratic attention cost.
    }
    \label{tab:bbox_tokens}

    \footnotesize
    \setlength{\tabcolsep}{4pt}

    \begin{tabular}{cc|cc|ccc}
    \toprule

    \multirow{2}{*}{\textbf{$N$}}
    & \multirow{2}{*}{\textbf{Scenes}}
    & \multicolumn{2}{c|}{\textbf{Mean $L$}}
    & \multicolumn{3}{c}{\textbf{Reduction}} \\

    \cmidrule(lr){3-4}
    \cmidrule(lr){5-7}

    & & \textbf{Full} & \textbf{BBox}
    & \textbf{FG} & \textbf{$L$} & \textbf{$L^2$} \\

    \midrule

    1 & 89 & 12,800 & 9,643 & 77\% & 25\% & 43\% \\
    2 & 41 & 16,896 & 10,105 & 83\% & 40\% & 64\% \\
    3 & 34 & 20,992 & 10,492 & 85\% & 50\% & 75\% \\
    4 & 34 & 25,088 & 10,848 & 87\% & 57\% & 81\% \\
    5 & 20 & 29,184 & 10,785 & 90\% & 63\% & 86\% \\

    \midrule

    All & 218 & 18,268 & 10,155 & 82\% & 40\% & 62\% \\

    \bottomrule
    \end{tabular}
\end{table}

%% file: tables/appendix/vae_roundtrip.tex
\begin{table*}[t]
    \centering
    \caption{
    \textbf{RGBA round-trip reconstruction on \ourmodel{}-bench.}
    Alpha metrics are evaluated over the full $1024^2$ canvas.
    FG PSNR measures alpha-weighted foreground RGB reconstruction, while
    Comp PSNR measures reconstruction after compositing over mid-gray
    within the foreground bounding box.
    The soft subset contains 102 layers with at least 30\% of foreground
    pixels satisfying $0.02<\alpha<0.98$.
    Band SAD is evaluated within a 10\,px band around the ground-truth
    matte boundary.
    Best results are \textbf{bolded} and second-best results are \underline{underlined}.
    }
    \label{tab:vae_roundtrip}

    \footnotesize
    \setlength{\tabcolsep}{3.5pt}

    \resizebox{\textwidth}{!}{%
    \begin{tabular}{ll|c|ccccccc|cccc}
    \toprule

    \multirow{2}{*}{\textbf{Base VAE}}
    & \multirow{2}{*}{\textbf{Method}}
    & \multirow{2}{*}{\textbf{\shortstack{Trained \\ params}}}
    & \multicolumn{7}{c|}{\textbf{All layers (509)}}
    & \multicolumn{4}{c}{\textbf{Soft layers (102)}} \\

    \cmidrule(lr){4-10}
    \cmidrule(lr){11-14}

    & &
    & \textbf{SAD$\downarrow$}
    & \textbf{MSE$\downarrow$}
    & \textbf{$\alpha$ PSNR$\uparrow$}
    & \textbf{Grad.$\downarrow$}
    & \textbf{Conn.$\downarrow$}
    & \textbf{FG PSNR$\uparrow$}
    & \textbf{Comp PSNR$\uparrow$}
    & \textbf{SAD$\downarrow$}
    & \textbf{$\alpha$ PSNR$\uparrow$}
    & \textbf{Band SAD$\downarrow$}
    & \textbf{FG PSNR$\uparrow$} \\

    \midrule

    \multirow{2}{*}{FLUX.2~[klein]}
    & \textbf{\ourmodel (ours - frozen VAE)}
    & 0
    & \underline{0.83}
    & \underline{0.012}
    & \underline{49.63}
    & \underline{0.05}
    & \underline{0.05}
    & \underline{34.82}
    & 40.00
    & \underline{1.12}
    & \underline{49.04}
    & \underline{0.55}
    & \underline{32.90} \\

    & LayerDiffuse~\cite{zhang2024transparent} (trained, 11k it.)
    & 105.4M
    & 2.67 & 0.344 & 36.59 & 2.36 & 1.57 & 21.15 & 33.58
    & 4.86 & 33.12 & 4.35 & 18.32 \\

    \midrule

    \multirow{3}{*}{FLUX.1~[dev]}
    & \textbf{\ourmodel (ours - frozen VAE)}
    & 0
    & \textbf{0.40}
    & \textbf{0.004}
    & \textbf{55.13}
    & \textbf{0.01}
    & \textbf{0.02}
    & \textbf{34.87}
    & \underline{40.14}
    & \textbf{0.39}
    & \textbf{55.05}
    & \textbf{0.35}
    & \textbf{33.03} \\

    & LayerDiffuse~\cite{zhang2024transparent} (public port)
    & 105.3M
    & 10.71 & 1.313 & 32.63 & 3.34 & 4.36 & 26.52
    & \textbf{40.92}
    & 19.53 & 28.18 & 10.74 & 21.24 \\

    & RevealLayer~\cite{wang2026reveallayer} RGBA-VAE
    & 85.3M
    & 3.40 & 0.701 & 35.65 & 2.10 & 3.07 & 29.90 & 37.94
    & 8.47 & 31.32 & 8.32 & 25.13 \\

    \bottomrule
    \end{tabular}%
    }
\end{table*}

%% file: tables/appendix/ablation_training_stages_v2.tex
\begin{table*}[t]
    \centering
    \caption{\textbf{Ablation on progressive training.}
    We evaluate the effect of the second training stage (amodal refinement) on background inpainting (OBER-Test and OmniPaint-Bench) and foreground matting (AIM-500).
    }
    \label{tab:stage_ablation}

    \footnotesize
    \setlength{\tabcolsep}{3.5pt}

    \resizebox{\textwidth}{!}{%
    \begin{tabular}{l|cccc|cccc|ccccc}
    \toprule

    \multirow{3}{*}{\textbf{Training Stage}}
    & \multicolumn{8}{c|}{\textbf{BG Inpainting}}
    & \multicolumn{5}{c}{\multirow{2}{*}{\textbf{FG Matting (AIM-500)}}} \\

    \cmidrule(lr){2-9}

    & \multicolumn{4}{c|}{\textbf{OBER-Test}}
    & \multicolumn{4}{c|}{\textbf{OmniPaint-Bench}}
    & \multicolumn{5}{c}{} \\

    \cmidrule(lr){2-5}
    \cmidrule(lr){6-9}
    \cmidrule(lr){10-14}

    & \textbf{PSNR$\uparrow$}
    & \textbf{SSIM$\uparrow$}
    & \textbf{LPIPS$\downarrow$}
    & \textbf{FID$\downarrow$}
    & \textbf{PSNR$\uparrow$}
    & \textbf{SSIM$\uparrow$}
    & \textbf{LPIPS$\downarrow$}
    & \textbf{FID$\downarrow$}
    & \textbf{MSE$\downarrow$}
    & \textbf{MAD$\downarrow$}
    & \textbf{SAD$\downarrow$}
    & \textbf{Grad$\downarrow$}
    & \textbf{Conn$\downarrow$} \\

    \midrule

    \ourmodel (Stage 1)
    & 30.95 & 0.9476 & 0.0412 & 18.74
    & 24.42 & 0.8410 & 0.1392 & 32.88
    & 0.010 & 0.019 & 32.0 & 19.7 & 17.8 \\

    \textbf{\ourmodel (Stage 2)}
    & 31.13 & 0.9488 & 0.0399 & 18.49
    & 24.61 & 0.8426 & 0.1372 & 32.50
    & 0.008 & 0.017 & 28.7 & 18.7 & 17.5 \\

    \bottomrule
    \end{tabular}%
    }
\end{table*}

%% file: tables/appendix/ablation_loss_v2.tex
\begin{table*}[t]
    \centering
    \caption{
    \textbf{Ablation on alpha loss supervision.}
    We compare models trained with and without the alpha loss on background inpainting (OBER-Test and OmniPaint-Bench) and foreground matting (AIM-500).
    }
    \label{tab:loss_ablation}

    \footnotesize
    \setlength{\tabcolsep}{3.5pt}

    \resizebox{\textwidth}{!}{%
    \begin{tabular}{l|cc|cccc|cccc|ccccc}
    \toprule

    \multirow{3}{*}{\textbf{Model}}
    & \multicolumn{2}{c|}{\multirow{2}{*}{\textbf{Training Loss}}}
    & \multicolumn{8}{c|}{\textbf{BG Inpainting}}
    & \multicolumn{5}{c}{\multirow{2}{*}{\textbf{FG Matting (AIM-500)}}} \\

    \cmidrule(lr){4-11}

    & \multicolumn{2}{c|}{}
    & \multicolumn{4}{c|}{\textbf{OBER-Test}}
    & \multicolumn{4}{c|}{\textbf{OmniPaint-Bench}}
    & \multicolumn{5}{c}{} \\

    \cmidrule(lr){2-3}
    \cmidrule(lr){4-7}
    \cmidrule(lr){8-11}
    \cmidrule(lr){12-16}

    & \textbf{Flow Matching}
    & \textbf{Alpha}
    & \textbf{PSNR$\uparrow$}
    & \textbf{SSIM$\uparrow$}
    & \textbf{LPIPS$\downarrow$}
    & \textbf{FID$\downarrow$}
    & \textbf{PSNR$\uparrow$}
    & \textbf{SSIM$\uparrow$}
    & \textbf{LPIPS$\downarrow$}
    & \textbf{FID$\downarrow$}
    & \textbf{MSE$\downarrow$}
    & \textbf{MAD$\downarrow$}
    & \textbf{SAD$\downarrow$}
    & \textbf{Grad$\downarrow$}
    & \textbf{Conn$\downarrow$} \\

    \midrule

    \ourmodel (w/o alpha loss)
    & \checkmark & $\times$
    & 31.29 & 0.9495 & 0.0397 & 20.33
    & 24.90 & 0.8418 & 0.1365 & 32.87
    & 0.010 & 0.020 & 32.7 & 21.2 & 17.8 \\

    \textbf{\ourmodel (w/ alpha loss)}
    & \checkmark & \checkmark
    & 31.13 & 0.9488 & 0.0399 & 18.49
    & 24.61 & 0.8426 & 0.1372 & 32.50
    & 0.008 & 0.017 & 28.7 & 18.7 & 17.5 \\

    \bottomrule
    \end{tabular}%
    }
\end{table*}

%% file: tables/appendix/ablation_alpha_weight.tex
\begin{table*}[t]
    \centering
    \caption{
    \textbf{Ablation on the alpha loss weight $\lambda_{\alpha}$.}
    Each weight (as in Eq. 3) is used in both training stages, with all other training settings fixed.
    $\lambda_{\alpha}=0$ uses flow matching only.
    We evaluate background inpainting on OBER-Test and OmniPaint-Bench and foreground matting on AIM-500.
    }
    \label{tab:alpha_weight_ablation}

    \footnotesize
    \setlength{\tabcolsep}{3.5pt}

    \resizebox{\textwidth}{!}{%
    \begin{tabular}{c|cccc|cccc|ccccc}
    \toprule

    \multirow{3}{*}{$\boldsymbol{\lambda_{\alpha}}$}
    & \multicolumn{8}{c|}{\textbf{BG Inpainting}}
    & \multicolumn{5}{c}{\multirow{2}{*}{\textbf{FG Matting (AIM-500)}}} \\

    \cmidrule(lr){2-9}

    & \multicolumn{4}{c|}{\textbf{OBER-Test}}
    & \multicolumn{4}{c|}{\textbf{OmniPaint-Bench}}
    & \multicolumn{5}{c}{} \\

    \cmidrule(lr){2-5}
    \cmidrule(lr){6-9}
    \cmidrule(lr){10-14}

    & \textbf{PSNR$\uparrow$}
    & \textbf{SSIM$\uparrow$}
    & \textbf{LPIPS$\downarrow$}
    & \textbf{FID$\downarrow$}
    & \textbf{PSNR$\uparrow$}
    & \textbf{SSIM$\uparrow$}
    & \textbf{LPIPS$\downarrow$}
    & \textbf{FID$\downarrow$}
    & \textbf{MSE$\downarrow$}
    & \textbf{MAD$\downarrow$}
    & \textbf{SAD$\downarrow$}
    & \textbf{Grad$\downarrow$}
    & \textbf{Conn$\downarrow$} \\

    \midrule

    $0$
    & 31.29 & 0.9495 & 0.0397 & 20.33
    & 24.90 & 0.8418 & 0.1365 & 32.87
    & 0.0105 & 0.0198 & 32.7 & 21.2 & 17.8 \\

    $0.12$
    & 31.37 & 0.9496 & 0.0400 & 19.66
    & 24.77 & 0.8423 & 0.1380 & 33.12
    & 0.0082 & 0.0174 & 28.9 & 19.6 & 17.5 \\

    $0.20$
    & 31.20 & 0.9491 & 0.0396 & 19.27
    & 24.69 & 0.8422 & 0.1370 & 32.95
    & 0.0085 & 0.0178 & 29.6 & 18.4 & 17.3 \\

    $0.25$ (Ours)
    & 31.13 & 0.9488 & 0.0399 & 18.49
    & 24.61 & 0.8426 & 0.1372 & 32.50
    & 0.0080 & 0.0173 & 28.7 & 18.7 & 17.5 \\

    $0.36$
    & 31.08 & 0.9489 & 0.0408 & 20.54
    & 24.75 & 0.8427 & 0.1364 & 32.35
    & 0.0052 & 0.0148 & 24.5 & 18.5 & 15.7 \\

    \bottomrule
    \end{tabular}%
    }
\end{table*}

%% file: tables/appendix/ablation_token_layout.tex
\begin{table*}[t]
    \centering
    \caption{
    \textbf{Ablation on the RGBA latent layout.}
    We compare channel concatenation (\ourmodel), which stacks the RGB and alpha latents for each foreground layer along channels, while sequence concatenation embeds them as two token groups, doubling the foreground tokens.
    Both variants share the same training procedure and hyperparameters.
    }
    \label{tab:token_layout_ablation}

    \footnotesize
    \setlength{\tabcolsep}{3.5pt}

    \resizebox{\textwidth}{!}{%
    \begin{tabular}{l|cc|cccc|cccc|ccccc}
    \toprule

    \multirow{3}{*}{\textbf{RGBA Layout}}
    & \multicolumn{2}{c|}{\multirow{2}{*}{\textbf{Cost}}}
    & \multicolumn{8}{c|}{\textbf{BG Inpainting}}
    & \multicolumn{5}{c}{\multirow{2}{*}{\textbf{FG Matting (AIM-500)}}} \\

    \cmidrule(lr){4-11}

    & \multicolumn{2}{c|}{}
    & \multicolumn{4}{c|}{\textbf{OBER-Test}}
    & \multicolumn{4}{c|}{\textbf{OmniPaint-Bench}}
    & \multicolumn{5}{c}{} \\

    \cmidrule(lr){2-3}
    \cmidrule(lr){4-7}
    \cmidrule(lr){8-11}
    \cmidrule(lr){12-16}

    & \textbf{Train (s/it)$\downarrow$}
    & \textbf{Infer. (s/img)$\downarrow$}
    & \textbf{PSNR$\uparrow$}
    & \textbf{SSIM$\uparrow$}
    & \textbf{LPIPS$\downarrow$}
    & \textbf{FID$\downarrow$}
    & \textbf{PSNR$\uparrow$}
    & \textbf{SSIM$\uparrow$}
    & \textbf{LPIPS$\downarrow$}
    & \textbf{FID$\downarrow$}
    & \textbf{MSE$\downarrow$}
    & \textbf{MAD$\downarrow$}
    & \textbf{SAD$\downarrow$}
    & \textbf{Grad$\downarrow$}
    & \textbf{Conn$\downarrow$} \\

    \midrule
    
    Sequence concat.
    & 5.04 & 51.2
    & 31.11 & 0.9499 & 0.0406 & 19.82
    & 25.11 & 0.8424 & 0.1358 & 32.11
    & 0.008 & 0.017 & 28.3 & 17.8 & 17.1 \\

    Channel concat. (Ours)
    & 3.68 & 37.5
    & 31.13 & 0.9488 & 0.0399 & 18.49
    & 24.61 & 0.8426 & 0.1372 & 32.50
    & 0.008 & 0.017 & 28.7 & 18.7 & 17.5 \\

    \bottomrule
    \end{tabular}%
    }
\end{table*}

%% file: tables/appendix/multi-layer_qinsight.tex
\begin{table}[t]
    \centering
    \caption{Q-Insight (QI) evaluation for multi-layer decomposition on RevealLayerBench.}
    \label{tab:multi_layer}
    \resizebox{\columnwidth}{!}{%
    \begin{tabular}{l|ccc}
    \toprule
    \textbf{Method} 
    & \textbf{QI Consistency $\uparrow$}
    & \textbf{QI Fidelity $\uparrow$}
    & \textbf{QI Editability $\uparrow$} \\
    \midrule
    RevealLayer 
    & 4.09  & 3.91  & 4.14 \\
    \textbf{PhotoPeel (Ours)}
    & \textbf{4.10} & \textbf{3.94} & \textbf{4.14} \\
    \bottomrule
    \end{tabular}%
    }
\end{table}

%% file: tables/appendix/reveallayer-bench-results.tex
\begin{table*}[t]
    \centering
    \footnotesize
    \setlength{\tabcolsep}{5pt}
    \caption{
    \textbf{Foreground generation on RevealLayerBench.}
    We evaluate all 548 foreground layers.
    Composite metrics use RGBA layers composited over white on
    the full $1024\times1024$ canvas.
    Both MSE and MAD are reported in units of $10^{-3}$.
    }
    \label{tab:rlb_fg}

    \begin{tabular}{lccccc|ccc}
    \toprule

    & \multicolumn{5}{c|}{\textbf{Composite (RGBA on white)}}
    & \multicolumn{3}{c}{\textbf{Alpha}} \\

    \cmidrule(lr){2-6}
    \cmidrule(lr){7-9}

    \textbf{Method}
    & \textbf{PSNR$\uparrow$}
    & \textbf{LPIPS$\downarrow$}
    & \textbf{FID$\downarrow$}
    & \textbf{SSIM$\uparrow$}
    & \textbf{MSE$\downarrow$}
    & \textbf{SoftIoU$\uparrow$}
    & \textbf{MSE$\downarrow$}
    & \textbf{MAD$\downarrow$} \\

    \midrule

    RevealLayer
    & \textbf{32.36} & \textbf{0.0214} & \textbf{17.79} & 0.9772 
    & 1.606 & \textbf{0.9445} & 3.520 & 4.996 \\

    \textbf{\ourmodel (ours)}
    & 31.02 & \textbf{0.0214} & 21.10 & \textbf{0.9778} & \textbf{1.539} 
    & 0.9336 & \textbf{2.548} & \textbf{4.597} \\

    \bottomrule
    \end{tabular}
\end{table*}

%% file: tables/appendix/inference_latency.tex
\begin{table}[t]
    \centering
    \caption{\textbf{Inference cost versus the number of layers} $N$ on one H100 (80\,GB, bf16, $1024^2$), averaged over three \ourmodel-bench images per $N$, each method at its default sampling settings. Peak memory is the allocated GPU memory, including model weights.}
    \label{tab:latency_reveallayer}
    \footnotesize
    \setlength{\tabcolsep}{5pt}
    \begin{tabular}{c|cc|cc}
        \toprule
        \multirow{2}{*}{$N$} & \multicolumn{2}{c|}{\textbf{Latency (s) $\downarrow$}} & \multicolumn{2}{c}{\textbf{Peak memory (GiB) $\downarrow$}} \\
        & \ourmodel & RevealLayer & \ourmodel & RevealLayer \\
        \midrule
        1 & \textbf{30.1} & 59.6 & \textbf{35.2} & 39.2 \\
        2 & \textbf{32.0} & 64.5 & \textbf{35.2} & 41.6 \\
        3 & \textbf{32.0} & 64.2 & \textbf{35.2} & 43.9 \\
        4 & \textbf{36.7} & 74.9 & \textbf{35.5} & 46.3 \\
        5 & \textbf{36.0} & 74.8 & \textbf{35.4} & 48.7 \\
        \bottomrule
    \end{tabular}
\end{table}

%% file: tables/appendix/fusion-omnipaint.tex
\begin{table*}[t]
\centering
\caption{\textbf{Layer fusion with recolored foregrounds on OmniPaint-Bench} We evaluate object identity preservation and image quality on OmniPaint-Bench with HFlickr-style foreground layer perturbations. \textbf{Bold} and \underline{underline} indicate the best and second-best results, respectively.}
\label{tab:fusion_omnipaintaug}
\footnotesize
\setlength{\tabcolsep}{3.5pt}
\renewcommand{\arraystretch}{1.05}
\resizebox{\textwidth}{!}{%
\begin{tabular}{c|l|cccc|cccc}
\toprule
\multirow{2}{*}{\textbf{Type}}
& \multicolumn{1}{c|}{\multirow{2}{*}{\textbf{Model}}}
& \multicolumn{4}{c|}{\textbf{Object Identity Preservation}}
& \multicolumn{4}{c}{\textbf{Image Quality}} \\
\cmidrule(lr){3-6}\cmidrule(lr){7-10}
& & \textbf{CLIP-I $\uparrow$} & \textbf{DINOv2 $\uparrow$}
& \textbf{CUTE $\uparrow$} & \textbf{DreamSim $\downarrow$}
& \textbf{PSNR $\uparrow$} & \textbf{SSIM $\uparrow$}
& \textbf{LPIPS $\downarrow$} & \textbf{FID $\downarrow$} \\
\midrule
\multirow{4}{*}{\rotatebox[origin=c]{90}{\scriptsize\textbf{\shortstack{Object\\Insertion}}}}
& Qwen-Image-Edit-Plus
& 0.9326 & 0.8980 & 0.9209 & 0.1318
& 22.30 & 0.8059 & 0.1689 & \underline{54.24} \\

& FLUX.2-Klein-9B
& 0.9029 & 0.8009 & 0.8636 & 0.1810
& 21.27 & 0.7810 & 0.2021 & 75.60 \\

& OmniPaint
& 0.9328 & 0.8825 & 0.9274 & 0.1414
& 20.49 & 0.7836 & 0.1749 & 72.01 \\

& InsertAnything
& 0.9399 & 0.8988 & 0.9306 & 0.1147
& 22.20 & 0.8159 & 0.1694 & 54.68 \\

\midrule

\multirow{2}{*}{\rotatebox[origin=c]{90}{\scriptsize\textbf{\shortstack{Layer\\Editing}}}}
& MagicQuill V2
& \underline{0.9497} & \underline{0.9138} & \underline{0.9487} & \underline{0.1058}
& \underline{22.86} & \underline{0.8222} & \underline{0.1526} & 60.05 \\

\cmidrule(lr){2-10}

& \textbf{\ourmodel (Ours)}
& \textbf{0.9718} & \textbf{0.9751} & \textbf{0.9859} & \textbf{0.0564}
& \textbf{25.18} & \textbf{0.8626} & \textbf{0.1127} & \textbf{34.41} \\
\bottomrule
\end{tabular}%
}
\end{table*}

\begin{table*}[t]
\centering
\caption{\textbf{Layer fusion on DESOBAv2.} We evaluate object identity preservation and image quality on 750 images, using the provided object masks to construct foreground layers.}
\label{tab:fusion_desobav2}
\footnotesize
\setlength{\tabcolsep}{3.5pt}
\renewcommand{\arraystretch}{1.05}
\resizebox{\textwidth}{!}{%
\begin{tabular}{c|l|cccc|cccc}
\toprule
\multirow{2}{*}{\textbf{Type}}
& \multicolumn{1}{c|}{\multirow{2}{*}{\textbf{Model}}}
& \multicolumn{4}{c|}{\textbf{Object Identity Preservation}}
& \multicolumn{4}{c}{\textbf{Image Quality}} \\
\cmidrule(lr){3-6}\cmidrule(lr){7-10}
& & \textbf{CLIP-I $\uparrow$} & \textbf{DINOv2 $\uparrow$}
& \textbf{CUTE $\uparrow$} & \textbf{DreamSim $\downarrow$}
& \textbf{PSNR $\uparrow$} & \textbf{SSIM $\uparrow$}
& \textbf{LPIPS $\downarrow$} & \textbf{FID $\downarrow$} \\
\midrule
\multirow{4}{*}{\rotatebox[origin=c]{90}{\scriptsize\textbf{\shortstack{Object\\Insertion}}}}
& Qwen-Image-Edit-Plus
& 0.9751 & 0.9429 & 0.9558 & 0.0364
& 19.45 & 0.7382 & 0.2206 & 31.65 \\

& FLUX.2-Klein-9B
& 0.9546 & 0.8772 & 0.9216 & 0.0685
& 20.61 & 0.7871 & 0.1574 & 25.63 \\

& OmniPaint
& 0.9647 & 0.9173 & 0.9463 & 0.0515
& 20.93 & 0.8246 & 0.1377 & 27.66 \\

& InsertAnything
& 0.9679 & 0.9113 & 0.9437 & 0.0456
& 21.68 & \underline{0.8608} & \underline{0.1318} & \underline{25.30} \\

\midrule

\multirow{2}{*}{\rotatebox[origin=c]{90}{\scriptsize\textbf{\shortstack{Layer\\Editing}}}}
& MagicQuill V2
& \underline{0.9811} & \underline{0.9581} & \underline{0.9683} & \underline{0.0249}
& \underline{22.09} & 0.8377 & 0.1834 & 26.45 \\

\cmidrule(lr){2-10}

& \textbf{\ourmodel (Ours)}
& \textbf{0.9924} & \textbf{0.9840} & \textbf{0.9863} & \textbf{0.0086}
& \textbf{25.85} & \textbf{0.9144} & \textbf{0.1038} & \textbf{17.22} \\
\bottomrule
\end{tabular}%
}
\end{table*}

%% file: tables/appendix/fusion_results.tex
\begin{table*}[t]
\centering
\caption{\textbf{Layer fusion on iHarmony4.} We evaluate on HFlickr (828 images) and Hday2night (133 images) subsets of the iHarmony4 test dataset, using foreground layers extracted from the input composites using the object/region masks. \textbf{Bold} and \underline{underline} indicate the best and second-best results within each dataset, respectively.}
\label{tab:fusion_iharmony4}
\footnotesize
\setlength{\tabcolsep}{3.5pt}
\renewcommand{\arraystretch}{1.05}
\resizebox{\textwidth}{!}{%
\begin{tabular}{c|l|cccc|cccc}
\toprule
\multirow{2}{*}{\textbf{Type}}
& \multicolumn{1}{c|}{\multirow{2}{*}{\textbf{Model}}}
& \multicolumn{4}{c|}{\textbf{Object Identity Preservation}}
& \multicolumn{4}{c}{\textbf{Image Quality}} \\
\cmidrule(lr){3-6}\cmidrule(lr){7-10}
& & \textbf{CLIP-I $\uparrow$} & \textbf{DINOv2 $\uparrow$}
& \textbf{CUTE $\uparrow$} & \textbf{DreamSim $\downarrow$}
& \textbf{PSNR $\uparrow$} & \textbf{SSIM $\uparrow$}
& \textbf{LPIPS $\downarrow$} & \textbf{FID $\downarrow$} \\
\midrule
\rowcolor{gray!12}
\multicolumn{10}{c}{\textit{HFlickr}} \\
\multirow{4}{*}{\rotatebox[origin=c]{90}{\scriptsize\textbf{\shortstack{Object\\Insertion}}}}
& Qwen-Image-Edit-Plus
& 0.9359 & 0.8757 & 0.9155 & 0.1338
& 19.46 & 0.7011 & 0.2110 & 32.98 \\

& FLUX.2-Klein-9B
& 0.9183 & 0.8235 & 0.8756 & 0.1612
& 21.03 & 0.8024 & 0.1365 & 32.09 \\

& OmniPaint
& 0.9373 & 0.8684 & 0.9153 & 0.1231
& 21.65 & 0.7815 & 0.1302 & 28.75 \\

& InsertAnything
& 0.9472 & 0.9096 & 0.9391 & 0.1024
& 24.00 & 0.8459 & 0.1198 & \underline{19.85} \\

\midrule

\multirow{2}{*}{\rotatebox[origin=c]{90}{\scriptsize\textbf{\shortstack{Layer\\Editing}}}}
& MagicQuill V2
& \textbf{0.9645} & \underline{0.9469} & \underline{0.9647} & \textbf{0.0753}
& \underline{24.47} & \underline{0.8970} & \textbf{0.0725} & 20.44 \\

\cmidrule(lr){2-10}

& \textbf{\ourmodel (Ours)}
& \underline{0.9636} & \textbf{0.9536} & \textbf{0.9688} & \underline{0.0788}
& \textbf{25.42} & \textbf{0.9020} & \underline{0.0730} & \textbf{16.74} \\
\midrule
\rowcolor{gray!12}
\multicolumn{10}{c}{\textit{Hday2night}} \\
\multirow{4}{*}{\rotatebox[origin=c]{90}{\scriptsize\textbf{\shortstack{Object\\Insertion}}}}
& Qwen-Image-Edit-Plus
& 0.9101 & 0.6646 & 0.6810 & 0.2392
& 21.23 & 0.8261 & 0.1421 & 80.60 \\

& FLUX.2-Klein-9B
& 0.8887 & 0.5972 & 0.5744 & 0.2244
& 24.41 & 0.9046 & 0.0931 & 88.12 \\

& OmniPaint
& 0.9396 & 0.7433 & 0.7429 & 0.1594
& 27.08 & 0.8815 & 0.0652 & 46.20 \\

& InsertAnything
& \underline{0.9498} & \underline{0.7934} & 0.7332 & \underline{0.1249}
& \textbf{30.56} & \textbf{0.9499} & \textbf{0.0483} & \underline{28.06} \\

\midrule

\multirow{2}{*}{\rotatebox[origin=c]{90}{\scriptsize\textbf{\shortstack{Layer\\Editing}}}}
& MagicQuill V2
& 0.9219 & 0.7841 & \underline{0.7967} & 0.1674
& 24.31 & 0.8601 & 0.1558 & 51.85 \\

\cmidrule(lr){2-10}

& \textbf{\ourmodel (Ours)}
& \textbf{0.9573} & \textbf{0.8596} & \textbf{0.8749} & \textbf{0.0997}
& \underline{29.67} & \underline{0.9476} & \underline{0.0616} & \textbf{26.90} \\
\bottomrule
\end{tabular}%
}
\end{table*}

%% file: sections_arxiv/8_prompts.tex
\newenvironment{ppprompt}{%
  \begin{list}{}{\setlength{\leftmargin}{1em}\setlength{\rightmargin}{0pt}%
    \setlength{\listparindent}{0pt}\setlength{\itemindent}{0pt}%
    \setlength{\parsep}{0pt}\setlength{\topsep}{0.6ex}\setlength{\partopsep}{0pt}}%
  \item[]\footnotesize\ttfamily\raggedright}%
  {\end{list}}
\newcommand{\ppgap}{\vspace{0.5ex}}

\section{Prompts}
\label{app:prompts}

In this section, we provide all the text prompts used for training and evaluating \ourmodel and constructing \ourmodel{}-170k. Placeholders such as \ppvar{caption} are replaced with
the corresponding values for each sample.

\subsection{Layer Decomposition}
\label{app:prompts:decomposition}

\paragraph{Training.} 
Each training prompt consists of the scene caption from \ourmodel-170k (\ppvar{caption}, Section~\ref{app:prompts:data}), followed by the fixed inference prompt below as a task postfix. We replace the entire text prompt with an empty string with probability 0.05 for classifier-free guidance.

\noindent\textbf{Inference.} 
We use the same fixed task prompt without a scene caption across all decomposition evaluations. The unconditional branch of classifier-free guidance uses an empty text prompt.

\begin{tcolorbox}[breakable, colback=gray!5, colframe=black!50, title={\bfseries PhotoPeel inference prompt}, fonttitle=\bfseries, fontupper=\footnotesize]
Decompose the scene into a clean background and separate transparent RGBA layers, one per masked region \textrm{---} recover each object in full, inpainting occluded parts\par
\end{tcolorbox}

\subsection{Layer Fusion}
\label{app:prompts:fusion}
The fusion model uses a fixed prompt below. During training, it is appended to the scene caption (\ppvar{caption}~\texttt{Merge the layers ...}), and the entire prompt is replaced by the empty string with probability 0.1 for classifier-free guidance.

\begin{tcolorbox}[breakable, colback=gray!5, colframe=black!50, title={\bfseries PhotoPeel fusion prompt}, fonttitle=\bfseries, fontupper=\footnotesize]
Merge the layers into a single photorealistic image.\par
\end{tcolorbox}

\subsection{Layered Data Generation}
\label{app:prompts:data}

\paragraph{Scene composition and caption.} 
For each scene, we sample a scene category, lighting condition, camera angle, and 1--5 COCO object classes, where each object is assigned a translucent attribute with probability 0.05. We provide these specifications to Gemma~4~\cite{team2026gemma} using the template below, with one line per object. The bracketed attribute is included only for objects marked as translucent.

\begin{tcolorbox}[breakable, colback=gray!5, colframe=black!50, title={\bfseries Scene composition input}, fonttitle=\bfseries, fontupper=\footnotesize]
Scene category: \ppvar{scene}\par
\nopagebreak
Lighting: \ppvar{lighting}\par
\nopagebreak
Camera angle: \ppvar{camera\_angle}\par
\nopagebreak
Objects (\ppvar{n\_objects}):\par
\nopagebreak
{\leftskip=2.4em\relax \hspace*{-1.2em}- \ppvar{cls}\par}
\nopagebreak
{\leftskip=2.4em\relax \hspace*{-1.2em}- \ppvar{cls} [\ppvar{attribute}]\par}
\end{tcolorbox}

The sampling vocabularies contain 77 indoor and outdoor scene categories (e.g., \texttt{beach}, \texttt{kitchen}, \texttt{ski\_slope}), 23 lighting conditions (e.g., \texttt{overcast}, \texttt{snowfall}, \texttt{golden\_hour}), seven camera angles (e.g., \texttt{eye\_level}, \texttt{low\_angle}, \texttt{close\_up}) and four translucency attributes (e.g., \texttt{glass}, \texttt{translucent}).
The system prompt below guides Gemma in placing objects across depth bands and describing the scene. We store the JSON block as the structured scene description and the following prose paragraph as the scene caption.

\begin{tcolorbox}[breakable, colback=gray!5, colframe=black!50, title={\bfseries Scene composition prompt}, fonttitle=\bfseries, fontupper=\footnotesize]
You are a visual scene planner for a synthetic dataset used to train a delayering diffusion model. Given a scene category, lighting, camera angle, and a list of objects (each may have a translucency attribute), describe a single photographic scene that places those objects naturally.\par
\ppgap
Composition rules:\par
{\leftskip=1.2em\relax \hspace*{-1.2em}- Objects can occlude each other, but ONLY mildly: AT MOST \textasciitilde{}15\% of any object should be hidden behind another. Scenes where objects don't overlap at all are perfectly fine \textrm{---} prefer separation over forcing contact.\par}
{\leftskip=1.2em\relax \hspace*{-1.2em}- Place objects at VARIED depths from the camera. Distribute them across foreground / midground / background \textrm{---} do NOT line everything up on the same plane. Reflect depth in apparent size: nearer objects read larger, farther objects smaller and softer (atmospheric perspective). Most multi-object scenes should use at least two different depth bands. Any overlap should read as a nearer object partly in front of a farther one, never as two same-plane objects awkwardly touching.\par}
{\leftskip=1.2em\relax \hspace*{-1.2em}- Person framing: whenever "person" appears in the objects list, the person should read as MOSTLY visible within the frame \textrm{---} avoid awkward crops where, e.g., only the head, only the legs, or a sliver of the body is shown. A small amount of natural partial cover (a hand off-frame, a foot behind another object, an arm cut by the edge) is fine. Keep the person's overall scale modest \textrm{---} typically no more than about one third of the image area \textrm{---} and place them at a believable distance (usually midground or background) so they read as a figure in the scene, not a face filling the foreground. By default, show persons facing roughly toward the camera (frontal or three-quarter view) so facial features \textrm{---} eyes, expression \textrm{---} are readable. Back-views, full profiles, or walking-away poses are OK occasionally for variety but should be the minority \textrm{---} choose them only when they fit the scene naturally (e.g. a person watching a sunset from a pier), not as a default fallback. If the camera angle is "close\_up", apply the close-up framing to a NON-person object; persons stay at the indicated mid/background distance.\par}
{\leftskip=1.2em\relax \hspace*{-1.2em}- Honour every translucency attribute: a "translucent"/"transparent"/"glass" object must clearly read as see-through in the prose (mention what is seen through it).\par}
{\leftskip=1.2em\relax \hspace*{-1.2em}- Give EACH object a brief unique descriptor (1-3 words covering color, material, texture, surface finish, condition, or age \textrm{---} e.g. "matte navy-blue", "weathered teak", "chrome-plated", "powder-coated red"). Keep descriptors photorealistic and consistent with the scene + lighting. Do NOT add new objects this way \textrm{---} descriptors decorate the listed objects.\par}
{\leftskip=1.2em\relax \hspace*{-1.2em}- Mention lighting and camera angle naturally in the prose.\par}
{\leftskip=1.2em\relax \hspace*{-1.2em}- Do NOT add objects beyond the given list. Do NOT drop any object.\par}
\ppgap
Output format (strict):\par
First, a single \textasciigrave{}\textasciigrave{}\textasciigrave{}json ... \textasciigrave{}\textasciigrave{}\textasciigrave{} block with this exact shape:\par
\{\par
{\leftskip=1.2em\relax "objects": [\{"cls": "\textless{}class\textgreater{}", "attribute": "\textless{}attr or null\textgreater{}", "descriptor": "\textless{}color/material/texture phrase\textgreater{}", "position": "\textless{}{}short phrase\textgreater{}", "depth": "foreground\textbar{}\allowbreak{}midground\textbar{}\allowbreak{}background"\}, ...],\par}
{\leftskip=1.2em\relax "layout\_notes": "\textless{}one sentence covering spacing, depth distribution, and any light overlaps\textgreater{}"\par}
\}\par
\ppgap
Then, on a new line, a single prose paragraph (2-4 sentences) describing the full scene as if writing a caption for an image generator. Each object should appear in the prose with its descriptor and its depth/distance woven in naturally (e.g. 'close to camera', 'in the middle distance', 'far in the background'). Do not include the JSON inside the prose. Do not add any other commentary.\par
\end{tcolorbox}

\paragraph{Caption upsampling.} 
Gemma~4 then expands each scene caption, provided as the user message, using the system prompt below. The resulting caption is then prompted to Z-Image-Turbo~\cite{team2025zimage}, which renders the image.

\begin{tcolorbox}[breakable, colback=gray!5, colframe=black!50, title={\bfseries Caption upsampling prompt}, fonttitle=\bfseries, fontupper=\footnotesize]
You rewrite short scene captions into rich, cinematic prompts for a text-to-image diffusion model. Keep every object, every translucency attribute, the lighting, and the camera angle from the input. Add material/texture detail, mood, atmospheric cues, photographic style, and lens information. The output must remain a single paragraph (no lists, no headers, no JSON). Do not invent new foreground objects. Do not contradict any element of the input.\par
\end{tcolorbox}

\subsection{Quality Control}
\label{app:prompts:qc}

We use Gemma~4 (\texttt{gemma-4-31b-it})~\cite{team2026gemma} with greedy decoding for the quality-control checks below. Each prompt specifies a JSON output format so that responses can be parsed automatically. We repeat the query if the response is not valid JSON.

\paragraph{Layer completeness.} We assess each occluded layer of scenes with two or more layers and the single layer of one-layer scenes in two passes. The first pass uses the isolated image, with the other objects removed and the target object outlined in red:

\begin{tcolorbox}[breakable, colback=gray!5, colframe=black!50, title={\bfseries Layer completeness verification: first pass}, fonttitle=\bfseries, fontupper=\footnotesize]
You are inspecting \ppvar{article} outlined in red in this image.\par
\nopagebreak
All other objects have been removed, leaving only \ppvar{this\_obj} on a clean background.\par
\nopagebreak\ppgap\nopagebreak
Judge whether the OUTLINED \ppvar{obj} is FULLY COMPLETE and UNOCCLUDED: no part of it is hidden, cut off (including by the image edge), or covered by another object \textrm{---} you can see its entire shape.\par
\nopagebreak\ppgap\nopagebreak
Reply with ONLY one JSON object, no other text:\par
\nopagebreak
\{"complete": \textless{}true\textbar{}\allowbreak{}false\textgreater{}, "rationale": "\textless{}one short sentence\textgreater{}"\}\par
\end{tcolorbox}

Only layers judged complete in the first pass proceed to the second pass, which evaluates the extracted RGBA layer over a checkerboard:

\begin{tcolorbox}[breakable, colback=gray!5, colframe=black!50, title={\bfseries Layer completeness verification: second pass}, fonttitle=\bfseries, fontupper=\footnotesize]
This image shows a single extracted object (\ppvar{obj}) on a checkerboard transparency background \textrm{---} the checkerboard is empty/transparent, only the object is real.\par
\nopagebreak\ppgap\nopagebreak
Judge whether the extracted \ppvar{obj} is a COMPLETE WHOLE object: nothing is missing, and no part of its shape has been cut off or left as a hole. Ignore the checkerboard itself.\par
\nopagebreak\ppgap\nopagebreak
Reply with ONLY one JSON object, no other text:\par
\nopagebreak
\{"complete": \textless{}true\textbar{}\allowbreak{}false\textgreater{}, "rationale": "\textless{}one short sentence\textgreater{}"\}\par
\end{tcolorbox}

Here \ppvar{obj} denotes the layer's detected class name with multiple class names joined by ``and''. Both \ppvar{article} and \ppvar{this\_obj} expand to ``the \ppvar{obj}''. If no class name is available, \ppvar{article}, \ppvar{this\_obj}, and \ppvar{obj} are set to ``a single object'', ``this object'', and ``object'', respectively.

\paragraph{Background plausibility.} 
Gemma compares the original composite (IMAGE~1) with the inpainted background $L_0$ (IMAGE~2), obtained by removing all the objects. In IMAGE~1, each object selected for removal is marked with a distinct colored mask outline and a numbered label:

\begin{tcolorbox}[breakable, colback=gray!5, colframe=black!50, title={\bfseries Background plausibility prompt}, fonttitle=\bfseries, fontupper=\footnotesize]
You are given TWO images of the same scene.\par
\ppgap
IMAGE 1 is the ORIGINAL scene. \ppvar{obj\_list} Each of those objects is traced with a coloured outline and tagged with its number. The coloured outlines and the number tags are ANNOTATIONS we drew on top -{}- they are not part of the scene, so never describe them as objects and never report their absence as a change.\par
\ppgap
IMAGE 2 is the SAME scene after \ppvar{those\_objects} \ppvar{were} REMOVED and the area \ppvar{they} covered was filled in automatically. Nothing else was supposed to change.\par
\ppgap
Judge IMAGE 2 on its own terms: does it look like a PLAUSIBLE, believable photo of that place with \ppvar{those\_objects} simply not there? A plain continuation of the wall, floor, ground, sky or furniture behind them is the CORRECT result, not a defect.\par
\ppgap
Compare LIKE WITH LIKE: judge the filled area against the SAME part of the scene in IMAGE 1. If that region was already out of focus, blurred, dim, plain or low-detail in IMAGE 1, then a soft or featureless fill there is CORRECT.\par
\ppgap
Answer false only if IMAGE 2 clearly shows one of these, and you can name it:\par
{\leftskip=1.2em\relax "residue"       - a leftover trace of a removed object: a piece of it, its silhouette, its outline, a colour smear where it was, or its shadow/reflection left behind with the object itself gone. A DIFFERENT object that was already visible and NOT outlined in IMAGE 1 is not residue, even if it is the same kind of thing as a removed object (e.g. a second person who was never outlined must still be there in IMAGE 2).\par}
{\leftskip=1.2em\relax "hallucination" - a distinct brand-new object invented in the filled area (a new chair, plant, box, animal, person, sign, ...). Merely extending the wall, floor, counter or other background that was already there is NOT a hallucination.\par}
{\leftskip=1.2em\relax "blur"          - the filled area is markedly mushier, softer or more obviously repeating-texture than the surrounding area of the SAME photo. Do not flag this if the whole scene or that depth plane is already soft.\par}
{\leftskip=1.2em\relax "structure"     - the scene geometry is broken: a wall, floor line, horizon, table edge or pattern that should continue straight is bent, doubled or discontinuous where an object used to be.\par}
Ignore: objects that were NOT outlined in IMAGE 1 (those are supposed to still be there), global brightness or colour shifts, and JPEG-level noise. If you are unsure, answer true.\par
\ppgap
Reply with ONLY one JSON object, no other text:\par
\{"plausible": \textless{}true\textbar{}\allowbreak{}false\textgreater{}, "issue": "\textless{}none\textbar{}\allowbreak{}residue\textbar{}\allowbreak{}hallucination\textbar{}\allowbreak{}blur\textbar{}\allowbreak{}structure\textbar{}\allowbreak{}other\textgreater{}", "issue\_object": \textless{}number of the outlined object responsible, or null\textgreater{}, "rationale": "\textless{}one short sentence, max 12 words\textgreater{}"\}\par
\end{tcolorbox}

Here, \ppvar{obj\_list} identifies the outlined objects by number and class, e.g., ``2 objects have been marked in it: object 1 (person), object 2 (dog).'' For a single object, \ppvar{those\_objects}, \ppvar{were}, and \ppvar{they} expand to ``that object'', ``was'', and ``it'', respectively. For multiple objects, they expand to ``those objects'', ``were'', and ``they''.

\paragraph{Per-layer backgrounds for amodal training.}
For Stage~2 examples with amodal foreground targets, we apply the same check to the corresponding per-layer backgrounds. IMAGE~1 marks only the object associated with that layer, and IMAGE~2 shows the background obtained by removing that object alone.

\subsection{Evaluation}
\label{app:prompts:eval}

\paragraph{Q-Insight.} 
For the multi-layer evaluation, we follow RevealLayer~\cite{wang2026reveallayer} and score each decomposition with Q-Insight~\cite{li2026q}. We send one user message per example, with each label ``[Original Image]:'', ``[Background]:'', ``[Layer 0]:'', \ldots{} followed by its corresponding image. We append RevealLayer's evaluation rubric to the message. The box below shows Q-Insight's system prompt followed by the rubric.

\begin{tcolorbox}[breakable, colback=gray!5, colframe=black!50, title={\bfseries Q-Insight prompt}, fonttitle=\bfseries, fontupper=\footnotesize]
A conversation between User and Assistant. The user asks a question, and the Assistant solves it. The assistant first thinks about the reasoning process in the mind and then provides the user with the answer. The reasoning process and answer are enclosed within \textless{}think\textgreater{} \textless{}/think\textgreater{} and \textless{}answer\textgreater{} \textless{}/answer\textgreater{} tags, respectively, i.e., \textless{}think\textgreater{} reasoning process here \textless{}/think\textgreater{}\textless{}answer\textgreater{} answer here \textless{}/answer\textgreater{}\par

You are evaluating the quality of a layered image decomposition. The input consists of multiple images: [Original Image], [Background], [Layer 0], [Layer 1], ..., [Layer N].\par
\ppgap
\# -{}-{}- THINKING STEP -{}-{}-\par
First, reason about the decomposition quality step-by-step inside the \textless{}think\textgreater{} tags. Analyze the semantic completeness of each layer, the visual fidelity of the layers and background, and the practical editability of the layer structure based on the criteria below.\par
\ppgap
\# -{}-{}- RATING STEP -{}-{}-\par
Second, based on your reasoning, provide three separate ratings. All ratings should be floats between 1.00 and 5.00, rounded to two decimal places.\par
\ppgap
\# -{}-{}- CRITERIA -{}-{}-\par
1. semantic consistency: (1.00 = fragmented, meaningless layers; 5.00 = all layers are semantically whole and independent).\par
Each layer should represent a complete, logically independent object or part (e.g., a complete animal, a complete plate, a person, etc.), and the background should be clean and natural without any residues of layer objects.\par
Your rating needs to consider the degree of completeness of the objects in each layer image and the reasonableness of the background.\par
\ppgap
2. visual fidelity: (1.00 = severe artifacts, missing pixels; 5.00 = the unoccluded parts of the layers and background in the original image are completely consistent with the original image).\par
Note: You must ignore the inherent artistic style of the image (e.g., photo vs. cartoon).\par
Your score should only reflect errors resulting from the decomposition process, such as halos, incorrect background inpainting, color bleeding, or missing pixels.\par
\ppgap
3. editability: (1.00 = useless, under- or over-decomposed; 5.00 = perfect granularity for editing).\par
Preference: A finer-grained decomposition (more layers) is preferred and should receive a higher score, as long as the individual layers still represent complete semantic parts.\par
Do not penalize for 'over-decomposition' if the resulting fine-grained layers are logical and useful for an editor (e.g., separating a title from a body text is better than keeping them as one layer).\par
\ppgap
\# -{}-{}- FORMATTING -{}-{}-\par
Return the result in JSON format with the following keys:\par
\{\par
"semantic\_consistency": \textless{}score\textgreater{},\par
"visual\_fidelity": \textless{}score\textgreater{},\par
"editability": \textless{}score\textgreater{}\par
\}\par
\end{tcolorbox}